\documentclass{article} %
\usepackage[utf8]{inputenc}
\usepackage{textcomp}
\usepackage{newunicodechar}
\newunicodechar{∼}{\textasciitilde}
\usepackage{iclr2027_conference,times}

\usepackage{amsmath,amsfonts,bm}

\def\eqref#1{equation~\ref{#1}}

\def\1{\bm{1}}

\DeclareMathAlphabet{\mathsfit}{\encodingdefault}{\sfdefault}{m}{sl}
\SetMathAlphabet{\mathsfit}{bold}{\encodingdefault}{\sfdefault}{bx}{n}

\usepackage{url}
\usepackage[colorlinks,breaklinks,pagebackref]{hyperref}
\usepackage{paralist}
\usepackage{multirow}
\usepackage{booktabs}
\usepackage{amsfonts}

\usepackage{bbold}
\usepackage{pifont}
\usepackage{enumitem}
\usepackage{booktabs}
\usepackage{multirow}
\usepackage{makecell}
\usepackage{colortbl}
\usepackage{array}
\usepackage{rotating}
\usepackage{tikz}
\usetikzlibrary{shapes, arrows.meta, positioning, calc, shadows, fit, shapes.callouts, backgrounds}
\tikzset{
  invisible/.style={opacity=0},
  visible on/.style={alt={#1{}{invisible}}},
  alt/.code args={<#1>#2#3}{
    \alt<#1>{\pgfkeysalso{#2}}{\pgfkeysalso{#3}} 
  },
}
\usetikzlibrary{positioning,calc,arrows.meta}
\usetikzlibrary{shapes.geometric, shadings, patterns}
\usepackage{pgfplots}
\usepackage{xcolor,pgf}
\usepgfplotslibrary{colorbrewer}
\pgfplotsset{compat=1.18}

\def\eg{\emph{e.g.},~}

\def\ie{\emph{i.e.},~}

\definecolor{CDspat}{rgb}{1.0, 0.8, 0.69}
\definecolor{CDloc}{rgb}{0.73, 0.850, 1.0}
\definecolor{CDnar}{rgb}{0.97, 0.76, 0.97}

\title{{\huge The Change You Want To Talk About}\\{\Large Spatial and narrative Change Detection in Earth\\Observation with a single VLM architecture}}

\iclrfinalcopy
\author{Yanis Benidir, Elliot Vincent, Clement Mallet \& Nicolas Gonthier \\
Univ. Gustave Eiffel, Géodata Paris, IGN, LASTIG \\
F-77454 Marne-la-Vallée, France \\
\texttt{\{firstname.lastname\}@ign.fr}
}

\newcommand{\xmark}{\textcolor{red}{\ding{55}}}
\newcommand{\tick}{$\checkmark$}
\newcommand{\PIPELINE}{\texttt{LOSCAR}}

\definecolor{ICLRrevision}{HTML}{2323FF}

\newcommand{\usertext}[1]{\textcolor{black}{#1}}
\newcommand{\modeltext}[1]{\textcolor{black}{#1}}
\tikzset{
    imgnode/.style={inner sep=0pt, minimum width=4cm, minimum height=4cm, draw=black!50, thick, fill=gray!10, align=center, font=\sffamily\footnotesize},
    imglabel/.style={font=\sffamily\footnotesize\bfseries, align=center},
    qabox/.style={draw=black!20, fill=gray!5, rounded corners, inner sep=10pt, text width=16.6cm-20pt, font=\sffamily\small},
    usertext/.style={font=\bfseries},
    modeltext/.style={font=\bfseries}
}

\begin{document}
\setlength{\leftmargini}{2em}

\maketitle

\begin{abstract}
Bi-temporal change detection (CD) of Earth Observation images is fragmented into disconnected spatial and textual prediction tasks. While recent vision language models (VLM) explore open-vocabulary and query-driven challenges, their semantic flexibility is often constrained by decoupled, post-hoc matching pipelines. Besides, they often struggle to capture fine-grained temporal dynamics and remain restricted to isolated tasks, such as dense prediction, captioning, or grounding. We propose \PIPELINE, a multi-task VLM capable of addressing diverse CD tasks under a unique paradigm, through specific prompting. By integrating a spatio-temporal architecture with a spatial decoder that translates multimodal features into dense image masks, our model jointly generates natural language descriptions and explicit spatial outputs under a continuous open-vocabulary regime. After multi-dataset training, our experiments show that \PIPELINE~achieves state-of-the-art results in change captioning while delivering accurate spatial localization and robust reasoning on complex semantic change trajectories.
\end{abstract}

\section{Introduction}
\label{sec:introduction}

Earth observation (EO) images are key for the continuous monitoring of our planet's surface. A pivotal task is semantic change detection (SCD), identifying and characterizing surface evolutions between remote sensing images \citep{Benidir_2025_CVPR}. 
The increased availability of very high resolution (VHR) images calls for solutions capable of interpreting complex  transitions \citep{Zheng_2023_ICCV,Madani_2026_WACV,GONTHIER2026105278} and neglecting pseudo-changes \citep{Zang_2025_CVPR}. Traditionally, SCD has been formulated as a dense prediction task (\textit{where}, \textit{what}).  Convolutional neural networks and transformers efficiently generate multi-class change masks \citep{10019593,corley2024change,11029181} but (i) remain limited to closed-set scenarios, and (ii) cannot naturally address user-specific queries (\textit{how much}, \textit{describe}, \textit{what replaced the forest?} \citep{Bernhard_2023_ICCV} or (iii) adapt to the multiple facets of changes \citep{10305516,ZHU2022113266}.

\begin{figure}[htbp]
\centering
\resizebox{\linewidth}{!}{
\begin{tikzpicture}[
    >=Stealth,
    font=\sffamily\small,
    inputbox/.style={draw=black!70, thick, fill=gray!5, rounded corners, text width=2.2cm, minimum height=1.2cm, align=center, inner sep=2mm},
    basebox/.style={draw=blue!80!black, thick, fill=blue!5, rounded corners, align=center, inner sep=3mm},
    contribbox/.style={draw=red!70!black, thick, fill=red!5, rounded corners, align=center, inner sep=2mm, font=\footnotesize\bfseries, minimum height=1.2cm},
    taskbox/.style={draw=green!60!black, thick, fill=green!5, rounded corners, text width=3.2cm, minimum height=1.2cm, align=center, inner sep=2mm},
    arrow/.style={->, thick, draw=black!70},
    dashedarrow/.style={->, thick, dashed, draw=gray!80}
]

\node[basebox, text width=2.6cm, minimum height=3.5cm] (vllm) at (0,1.2) {
    \textbf{Pre-trained VLM}\\[1mm]
    \footnotesize (VideoLLaMA3)\\[4mm]
    \textit{\scriptsize Spatio-temporal Fusion\\[1mm]\& Cross-Modal Alignment}
};

\node[inputbox] (img1) at (-4.2, 2.4) {Pre-event Image $(I_{pre})$};
\node[inputbox] (img2) at (-4.2, 0.8) {Post-event Image $(I_{post})$};
\node[inputbox] (textin) at (-4.2, -1.0) {Textual Query\\(Prompt)};

\node[draw=gray!50, dashed, thick, rounded corners, fit=(img1)(img2)(textin), inner sep=3mm] (inputgroup) {};
\node[below=0mm of inputgroup, font=\bfseries\footnotesize, text=gray!80!black] {Multimodal Inputs};

\draw[arrow] (img1.east) -- (img1.east -| vllm.west);
\draw[arrow] (img2.east) -- (img2.east -| vllm.west);
\draw[arrow] (textin.east) -| (vllm.south) node[pos=0.55, below, font=\scriptsize] {Conditioning};

\coordinate (col_fusion) at (3.5, 0);
\coordinate (col_decoders) at (7.8, 0);
\coordinate (col_tasks) at (12.5, 0);

\node[basebox, text width=2.4cm, minimum height=1.2cm, font=\footnotesize\bfseries] (tokenizer) at (col_decoders |- {0, 2.6}) {LLM Head\\\& Tokenizer};

\node[contribbox, text width=2.6cm] (fusion) at (col_fusion |- {0, 0.7}) {Cross-Modal\\Feature Fusion};

\node[contribbox, text width=3.2cm] (reldec) at (col_decoders |- {0, 1.2}) {Relevance Decoder\\(Binary Masking)};
\node[contribbox, text width=3.2cm] (chgdec) at (col_decoders |- {0, -0.2}) {Change Decoder\\(Binary Masking)};
\node[contribbox, text width=3.2cm] (semdec) at (col_decoders |- {0, -1.6}) {Semantic Decoder\\(64D dense Embeddings)};

\draw[thick, draw=black!70] (vllm.east |- {0, 2.3}) -- ++(1.885, 0) coordinate (hs_split) node[midway, above, font=\scriptsize] {Hidden States};
\draw[arrow] (hs_split) |- (tokenizer.west);
\draw[arrow] (hs_split) -| (fusion.90); 

\draw[arrow] (vllm.east |- {0, -0.35}) -| (fusion.270) node[pos=0.25, below, font=\scriptsize] {Visual Features};

\draw[arrow] (fusion.east) -| ([xshift=0.5cm]fusion.east) |- (reldec.west);
\draw[arrow] (fusion.east) -| ([xshift=0.5cm]fusion.east) |- (chgdec.west);
\draw[arrow] (fusion.east) -| ([xshift=0.5cm]fusion.east) |- (semdec.west);

\node[taskbox] (task_vqa) at (col_tasks |- {0, 2.6}) {\textbf{Narrative Tasks}\\[1mm]\footnotesize Change Captioning\\CDVQA};
\node[taskbox] (task_vg) at (col_tasks |- {0, 1}) {\textbf{Localization Tasks}\\[1mm]\footnotesize Visual Grounding\\Referring CD};
\node[taskbox] (task_cd) at (col_tasks |- {0, -1}) {\textbf{Spatial Prediction}\\[1mm]\footnotesize Binary CD\\Semantic CD\\Open-Vocabulary CD};

\node[draw=green!50, dashed, thick, rounded corners, fit=(task_vqa)(task_vg)(task_cd), inner sep=3mm] (taskgroup) {};
\node[below=0mm of taskgroup, font=\bfseries\footnotesize, text=green!80!black] {Downstream Tasks};

\draw[arrow] (tokenizer.east) -- (task_vqa.west);
\draw[arrow] (reldec.354) -- (task_vg.west);
\draw[arrow] (chgdec.355) -- (task_cd.161);
\draw[arrow] (semdec.358) -- (task_cd.200);

\begin{scope}[on background layer]
    \node[draw=black!40, dashed, thick, rounded corners, fill=gray!3, fit=(vllm)(tokenizer)(fusion)(reldec)(chgdec)(semdec), inner sep=5mm] (modelgroup) {};
    \node[above=-6mm of modelgroup, font=\bfseries, text=black!70] {\PIPELINE: Unified Vision-Language Bi-temporal Change Detection Architecture};
\end{scope}

\node[draw=blue!80!black, fill=blue!5, rounded corners, font=\scriptsize\bfseries, anchor=south west] at ([xshift=2mm, yshift=6mm]modelgroup.south west) {Base Model};
\node[draw=red!70!black, fill=red!5, rounded corners, font=\scriptsize\bfseries, anchor=south west] at ([xshift=3.0cm, yshift=6mm]modelgroup.south west) {Contributions};

\end{tikzpicture}
}
\caption{\textbf{Conceptual framework of \PIPELINE.} The pre-trained VLM handles initial multimodal alignment. Our novel decoding branches and feature fusion modules enable to both process text and images to natively solve narrative, localizing, and open-vocabulary tasks, without ad-hoc task-specific adaptation (dedicated output tokens, a second visual backbone, or LoRA adapters.}
\label{fig:multitasks_model}
\end{figure}
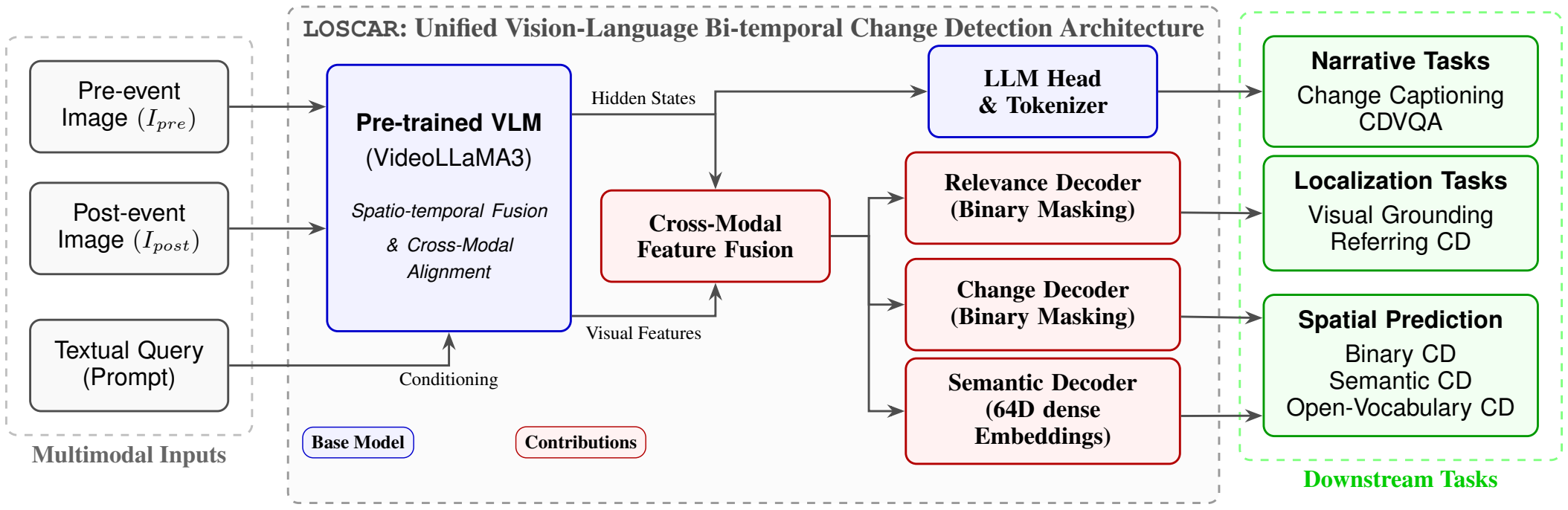

The recent explosion of vision language models (VLMs, \citep{llava, Qwen-VL, zhang2026unichangeunifyingchangedetection}) has introduced natural language as a flexible interface for querying EO images, with both visual question answering (VQA) and change captioning \citep{levircc, cai2025satcap}. These approaches are often limited by their purely textual outputs: they provide semantic context but fail to spatially ground these descriptions with precise, pixel-level masks (mainly bounding box coordinates as text). Conversely, \textit{open-vocabulary} CD models (OVCD, \citep{li2025dynamicearth,zhu2025univcd}) and text-guided referring tools \citep{wang2025lgcd, Korkmaz_2026_WACV} successfully generate masks based on text prompts. Yet, OVCD frameworks generally rely on decoupled, multi-stage pipelines or diffusion models to simulate textures for a small, manually curated set of prototypes (often a few dozen classes). They lack the conversational interface, reasoning depth, and genuine semantic scalability of a VLM. 
The intrinsic complexity of EO images requires to handle interpretation, abstraction, and explanation simultaneously. Captioning \citep{mmodalcc2025}, VQA \citep{yuan2022cdvqa}, visual grounding \citep{li2024changedquestionansweringgrounding}, referring \citep{Korkmaz_2026_WACV}, and OV semantic prediction \citep{guo2026opendpropenvocabularychangedetection} are closely intertwined tasks. Rather than addressing them through disjoint pipelines, we propose an end-to-end multi-task architecture that enables both spatial and narrative change detection within a single VLM, with direct application to localization tasks.

Our framework, termed \PIPELINE~ (\emph{Language-guided Open-vocabulary Semantic ChAnge Reasoning}), seamlessly couples  conversational reasoning with explicit, dense spatial maps. Grounded on a Video-Large Language Model (LLM) backbone \citep{damonlpsg2023videollama} handling bi-temporal EO  sequences, \PIPELINE~ processes text and images and simultaneously outputs both natural language and structured spatial masks (Fig.~\ref{fig:multitasks_model}). Beyond off-the-shelf VLM integration, we propose the following core mechanisms: \vspace{-0.3cm}
\begin{itemize}[itemsep=1pt,left=0pt]
    \item A novel spatial decoding mechanism: while standard VLMs output 1D textual tokens, we design an image decoder that produces dense global change masks and semantic maps guided by the textual reasoning, in order to tackle real EO applications. It applies cross-attention directly between the linearized visual patches and the LLM semantic hidden states, before explicitly folding them back into the spatial domain.
    \item A connection between textual and spatial predictions under a single architecture, without separate visual backbones: we reconstruct spatial features from the VLM own visual tokens, condition them on the full last-layer sequence rather than selected segmentation-token representations, and jointly train all modules end-to-end, without LoRA adapters. Spatial supervision shapes the shared visual representations used to generate textual answers, while textual supervision also shapes the representations used for spatial prediction.
   \item  A truly open-vocabulary semantic space: we transition from closed-set class logits to a continuous semantic space. Instead of relying on a-priori classes or texture generation, we leverage large language models to extract an expansive, unconstrained vocabulary directly from our dataset.
   \item Implicit referring: we isolate specific changes without annihilating the model's global scene understanding through a dynamic \textit{relevance mask}. Language acts as a filter, allowing us to localize a region targeted by a query, providing precise spatial grounding without additional annotation cost.
\end{itemize}
\noindent\textbf{Contributions.}
\begin{compactenum}
    \item A novel, end-to-end multi-task vision-language architecture for change detection. By jointly training on narrative and spatial objectives, \PIPELINE~ efficiently handles multiple CD tasks on Very High Resolution Earth Observation images. 
    \item A novel image decoder coupled with a genuine open-vocabulary strategy. Our model bridges the gap between conversational AI and pixel-perfect remote sensing predictions.
    \item A robust quantitative and qualitative evaluation across three VHR datasets. We demonstrate the effectiveness of our architecture on both text generation and visual grounding.
\end{compactenum}

\section{Related Work}
\label{sec:related}

CD methods fall into three main paradigms, each of which divided into two tasks (Tab.~\ref{tab:model-task-comparison}). 

\paragraph{Dense spatial predictions.}
\textbf{Semantic change detection} (SCD)  \citep{chen2021bit, zheng2021change} consists in predicting pixel-wise transitions. Most recent methods jointly infer semantic maps for each date and a binary change map~\citep{ding2024joint, chen2024changemamba, long2025bgsnet}. They remain  constrained by fixed taxonomies and closed-set supervision \citep{Benidir_2025_CVPR} and fail to handle other transition labels \citep{11205282,ZAN2025275}. UniChange targets to handle such limitation with textual instructions and dedicated output tokens \citep{zhang2026unichangeunifyingchangedetection}, but without joint narrative capacity. Alternatively, 
\textbf{open-vocabulary change detection} (OVCD) targets arbitrary changes defined by natural language or a given semantic label at inference \citep{free-cd_eccv}, often using multiple decoupled stages \citep{zheng2024segmentchange}: first, class-agnostic change proposals, followed by category assignment via visual prototypes or zero-shot matching against a set of target classes~\citep{li2025dynamicearth,dou2026adaptovcd}.  \citet{guo2026opendpropenvocabularychangedetection} focus on category identification and replace image-text matching with prototypes. \citet{zhu2025univcd} introduce a lightweight feature alignment module to bridge SAM2 spatial representations and CLIP semantic priors, enabling unsupervised OVCD without mask proposal generation. Alternatively, Seg2Change \citep{su2026seg2changeadaptingopenvocabularysemantic} limits the influence of pseudo-changes, removing intermediate mask generators \citep{li2025segearthov} and inherent thresholds. %

\paragraph{Localization approaches.} \textbf{Referring change detection} (RCD) identifies specific types of change guided by natural language prompts, typically via CLIP-based text embeddings. While \citet{Korkmaz_2026_WACV,wang2025lgcd} allow language to act as a semantic filter and improve cross-dataset generalization over SCD, they remain limited to category-level prompts over a closed set of trained classes. %
A related direction extends visual grounding to bi-temporal remote sensing, jointly addressing VQA and change region localization \citep{li2024changedquestionansweringgrounding}. We instead define \textbf{change-based visual grounding} (CVG) as a \textit{standalone} task that extends RCD in two directions: (i) supporting natural language queries that encode spatial and relational context beyond bare category names,%
and (ii) generalizing to an open vocabulary, enabling the detection of change types not seen during training %
\begin{table}[t]
    \centering
    \setlength{\tabcolsep}{3pt}
    \resizebox{\linewidth}{!}{
    \begin{tabular}{l|cccccccc|ccccccccccccccccc|c}
        \textbf{Task} & 
        \rotatebox{90}{\shortstack[l]{SCanNet \\ \scriptsize\citep{ding2024joint}}} &
        \rotatebox{90}{\shortstack[l]{MambaSCD \\ \scriptsize\citep{chen2024changemamba}}} & 
        \rotatebox{90}{\shortstack[l]{BGSNet \\ \scriptsize\citep{long2025bgsnet}}} & 
        \rotatebox{90}{\shortstack[l]{UniChange \\ \scriptsize\citep{zhang2026unichangeunifyingchangedetection}}} & 
        \rotatebox{90}{\shortstack[l]{RSICCformer \\ \scriptsize\citep{levircc}}} & 
        \rotatebox{90}{\shortstack[l]{SAT-Cap \\ \scriptsize\citep{cai2025satcap}}} & 
        \rotatebox{90}{\shortstack[l]{MModalCC \\ \scriptsize\citep{mmodalcc2025}}} & 
        \rotatebox{90}{\shortstack[l]{CDVQA \\ \scriptsize\citep{yuan2022cdvqa}}} & 
        \rotatebox{90}{\shortstack[l]{VisTA \\ \scriptsize\citep{li2024changedquestionansweringgrounding}}} & 
        \rotatebox{90}{\shortstack[l]{TEOChat \\ \scriptsize\citep{irvin2024teochat}}} & 
        \rotatebox{90}{\shortstack[l]{EarthDial \\ \scriptsize\citep{soni2025earthdial}}} & 
        \rotatebox{90}{\shortstack[l]{LG-CD \\ \scriptsize\citep{wang2025lgcd}}} & 
        \rotatebox{90}{\shortstack[l]{RCDNet \\ \scriptsize\citep{Korkmaz_2026_WACV}}} & 
        \rotatebox{90}{\shortstack[l]{UniVCD \\ \scriptsize\citep{zhu2025univcd}}} & 
        \rotatebox{90}{\shortstack[l]{M-C-I \\ \scriptsize\citep{li2025dynamicearth}}} & 
        \rotatebox{90}{\shortstack[l]{I-M-C \\ \scriptsize\citep{li2025dynamicearth}}} & 
        \rotatebox{90}{\shortstack[l]{AdaptOVCD \\ \scriptsize\citep{dou2026adaptovcd}}} & 
        \rotatebox{90}{\shortstack[l]{OpenDPR \\ \scriptsize\citep{guo2026opendpropenvocabularychangedetection}}} & 
        \rotatebox{90}{\shortstack[l]{Semantic-CC \\ \scriptsize\citep{zhu2024semantic}}} & 
        \rotatebox{90}{\shortstack[l]{MCI \\ \scriptsize\citep{liu2024change}}} & 
        \rotatebox{90}{\shortstack[l]{Change3D \\ \scriptsize\citep{Change3D}}} & 
        \rotatebox{90}{\shortstack[l]{RSUniVLM \\ \scriptsize\citep{liu2026rsunivlm}}} & 
        \rotatebox{90}{\shortstack[l]{DVLChat \\ \scriptsize\citep{xuan2025dynamicvl}}} & 
        \rotatebox{90}{\shortstack[l]{Change-LISA \\ \scriptsize\citep{ChangeLISA-2026}}} & 
        \rotatebox{90}{\shortstack[l]{Delta-LLaVa \\ \scriptsize\citep{li2026decodingdeltaunifyingremote}}} & 
        \rotatebox{90}{\shortstack[l]{\textbf{\PIPELINE}\\ \textbf{(Ours)}}} \\
        \midrule
        \rowcolor{CDspat} SCD & \tick & \tick & \tick & \tick &       &       &      &       &       &       &       & \tick & \tick & \tick & \tick & \tick & \tick & \tick & \tick & \tick  & \tick & \tick &    &\tick  & \tick & \tick \\
       \rowcolor{CDspat} OVCD &      &      &       &       &       &       &       &        &       &       &       &       &       & \tick & \tick & \tick & \tick & \tick &       &       &       &       &      & \tick & \tick & \tick \\
        \midrule

       \rowcolor{CDloc} RCD &     &       &       &       &       &       &       &       &       &       &       & \tick & \tick & \tick & \tick & \tick & \tick & \tick &       &        &       &       & \tick & \tick &     & \tick \\
           \rowcolor{CDloc}     CVG &   &    &       &       &       &       &       &      & \tick & \tick & \tick &       &       &       &       &       &       &       &       &       &       &       & \tick & \tick &    & \tick \\
                \midrule
     \rowcolor{CDnar}  CC  &    &   &       &       & \tick & \tick & \tick &       &       & \tick & \tick &       &       &       &       &       &       &       & \tick & \tick & \tick & \tick & \tick &    & \tick &  \tick \\
      \rowcolor{CDnar}  CDVQA &  &   &       &       &       &       &       & \tick & \tick & \tick & \tick &       &       &       &       &       &       &       &       &       &       & \tick & \tick &    & \tick & \tick \\
        \bottomrule
    \end{tabular}
    }
    \vspace{-5pt}
    \caption{\textbf{Existing models and supported tasks} (only with multitemporal inputs). Only \PIPELINE~supports the three CD paradigms. \textcolor{CDspat}{\textbf{Spatial prediction}}: SCD--Semantic CD;  OVCD--Open-vocabulary CD. \textcolor{CDloc}{\textbf{Localization}}: RCD--Referring CD; CVG--Change-based visual grounding; \textcolor{CDnar}{\textbf{Narrative}}: CC--Change captioning; CDVQA--CD-based visual question answering.}
    \label{tab:model-task-comparison}
\end{table}

\paragraph{Narrative tasks.} \textbf{Change captioning} (CC) generates natural language descriptions, leveraging  capabilities of Transformers \citep{levircc,cai2025satcap}, even with bi-temporal semantic masks as input \citep{mmodalcc2025}. VLMs now enable diverse conversational downstream tasks \citep{irvin2024teochat,soni2025earthdial}. Recent approaches \citep{zhu2024semantic,liu2024change,Change3D,liu2026rsunivlm} integrate a dedicated image branch alongside the captioning branch to jointly output a change mask. Our model extends this end-to-end through a dedicated image decoder. \textbf{Visual question answering} (VQA) in remote sensing \citep{lobry2020rsvqa} initially queries static images using natural language. Subsequent works \citep{zheng2021rsivqa} better align textual queries with visual EO (multitemporal) features. \citet{yuan2022cdvqa} introduce  temporal reasoning and answer explicit queries. VQA architectures require adaptations for question-conditioned dense prediction and for localization using multiple EO images \citep{li2024changedquestionansweringgrounding,rs18040541} and for more intuitive, fine-grained visual explanations \citep{Urooj_2021_CVPR,bazi2026revisitingchangevqaremote}. Beyond VQA, some models \citep{soni2025earthdial,irvin2024teochat} encode bounding-box coordinates directly within their textual outputs, \ie implicit CVG without a dedicated localization head (Tab.~\ref{tab:model-task-comparison}).

\paragraph{Multimodal large-language models in remote sensing.} The application of general-domain LLMs \citep{llava,damonlpsg2023videollama} to EO is challenged by the domain gap arising from the specific characteristics of VHR images. In many cases, CLIP visual encoding is coupled with a LLaMA2 or LLaVA text model  \citep{muhtar2024lhrs, kuckreja2024geochat,noman2025cdchat,li2026decodingdeltaunifyingremote}. Particular effort is devoted to improving instruction-following capabilities \citep{pang2024h2rsvlm} and predominantly process single-date imagery. %
Inspired by Change3D~\citep{Change3D}, %
we adopt a video-based approach, taking the VideoLLaMA3 \citep{videollama3} architecture as starting point.

Recent VLM-based visual grounding approaches have explored different paradigms for producing spatial outputs: textual coordinates \citep{zhou2024geoground}, or explicit bounding boxes and pixel-level masks with dedicated spatial modules \citep{zhang2023nextchat}. We adopt this direction and extend it to the bi-temporal setting by equipping a video-based VLM with an image decoder.

Several recent VLM initiatives have addressed multi-task CD challenges, albeit limited to two of the three paradigms: DVLChat \citep{xuan2025dynamicvl}, Delta-LLaVa \citep{li2026decodingdeltaunifyingremote}, and Change-LISA \citep{ChangeLISA-2026}, with limitations incompatible with a full task unification (mainly \textit{guidance} or \textit{conditioning}). In terms of language features, LLM hidden states are associated with dedicated output tokens in their spatial decoding pathways, reducing the sharing of textual and spatial supervision signals. For visual features. Change-LISA and DVLChat use or design an additional backbone and discard VLM own visual encoder for multimodal understanding and spatial prediction.

\section{Method}
\label{sec:method}

\subsection{Overview}

Change detection is traditionally formulated either as pixel-wise semantic segmentation over a closed set of classes or as natural-language descriptions of change. However, these formulations do not readily extend to jointly handle bi-temporal images and integrate tasks across the three  paradigms. \PIPELINE~introduces a \textbf{vision-language   model for change detection} that reformulates change detection as a \textit{multimodal reasoning problem}.
We propose a unique end-to-end VLM that unifies: (i) \textbf{query-driven}, \textbf{open-vocabulary} change analysis, (ii) \textbf{rich textual explanations} paired with spatial outputs, and (iii) multiple tasks within a \textbf{single architecture}. \PIPELINE~takes as input bi-temporal images and a textual query and generates both natural language answers and structured image-based outputs (semantic embeddings, global change masks, and query-specific relevance masks) conditioned jointly on the images and the query (Fig.~\ref{fig:architecture}). Our framework builds upon VideoLLaMA3~\citep{videollama3}, chosen for its native ability to process multi-frame inputs and its robust handling of variable spatial resolutions.

\input{figures/fig2_framework.tex}

\noindent\textbf{Vision encoder and tokenization.} We use the pretrained SigLIP-NaViT vision encoder. To handle very high resolution EO imagery without sacrificing fine-grained details, the model leverages the any-resolution vision tokenization (AVT) approach. AVT adapts the standard vision transformer architecture by replacing absolute position embeddings with 2D-rotary position embeddings (2D-RoPE). This dynamic tokenization enables that visual features are richly represented across varying spatial resolutions. Following  VideoLLaMA3, the vision encoder and the projector are fine-tuned to seamlessly integrate with AVT.

\noindent\textbf{LLM Backbone.} The reasoning component of our architecture is based on a Qwen2.5-7B language model~\citep{qwen2}. Bi-temporal images ($I_{pre}$ and $I_{post}$) are processed by the vision encoder into patch embeddings, projected, and then concatenated with the textual query tokens before being fed into the LLM. In this linear sequence, each patch and text token is represented as a high-dimensional vector in $\mathbb{R}^{d_{llm}}$ (where $d_{llm} = 3584$). The LLM generates the contextualized hidden states encoding multimodal information (Fig.~\ref{fig:multitasks_model} and~\ref{fig:architecture}).

\noindent\textbf{A single architecture.} Common CD approaches combine a multimodal model with a dedicated spatial backbone: DVLChat \citep{xuan2025dynamicvl} uses an additional SAM backbone, while UniChange \citep{zhang2026unichangeunifyingchangedetection} uses RSBuilding alongside its VLM. These components therefore rely on separate visual backbones. \PIPELINE~also includes specialized spatial decoders but reuses the VLM’s own visual encoder for both textual and spatial predictions: sharing and jointly training the visual representations used by both pathways allows the spatial supervision to shape the features used for textual answers, and, reciprocally, textual supervision to shape those used for spatial prediction.\vspace{-1em}

\subsection{Spatial Grounding via the Image Decoder}
\label{sec:spat_grounding}
While LLMs excel at generating textual descriptions, their outputs are inherently 1D. To generate pixel-wise change and semantic embeddings, we introduce a spatial Image Decoder. This module re-establishes the 2D spatial arrangement of the image tokens while conditioning them on the LLM's semantic hidden states. The decoding process follows five steps (see Fig.~\ref{fig:decoder_arch} in Appendix \ref{sec:supmat_image_decoder}):

\begin{compactenum}
    \item \textbf{Feature projection:} The raw visual tokens and the final LLM hidden states are independently projected to a lower-dimensional space $d_{dec} = 256$ using linear layers ($W_v, W_h \in \mathbb{R}^{3584 \times 256}$).
    \item \textbf{Cross-attention fusion:} We condition the visual features with the semantic information encoded by the LLM  with a multi-head cross-attention mechanism. The projected visual features act as the \textit{query}, while the projected LLM hidden states act as both the \textit{key} and the \textit{value}. A skip-connection is used: $F_{pre/post} = \text{query}_{pre/post} + \text{Attention}(\text{query}_{pre/post}, \text{key}, \text{value})$.
    \item \textbf{Spatial reshaping:} The fused 1D tokens are folded back into a 2D grid, preserving the original patch locations. For a standard $512 \times 512$ input image with a patch size of $14 \times 14$ pixels, this yields a dense latent feature map of size $37 \times 37 \times 256$.
    \item \textbf{U-Net decoding:} The 2D latent map is processed by a U-Net-style decoder. An initial bilinear upsampling scales the map to $64 \times 64$. Subsequent blocks, comprising double convolutions and ConvTranspose2D layers, progressively upsample the features back to the original image resolution.
    \item \textbf{Multi-branch decoders:} We instantiate parallel decoder branches for the different spatial tasks. The \textit{Change Decoder} takes the difference between the bi-temporal latent maps to output a binary $512 \times 512 \times 2$ map (change vs. no-change). The \textit{Embedding Decoder} processes each latent map individually to produce continuous feature representations for open-vocabulary semantics. Finally, a \textit{Relevance Decoder} outputs query-specific spatial masks.
\end{compactenum}
\vspace{-1em}
\subsection{Open-Vocabulary Semantics and Relevance Prediction}
We move beyond from closed-set classification  with an Embedding Decoder: it outputs a dense embedding map $M_{emb} \in \mathbb{R}^{512 \times 512 \times 64}$, where $64$ is our  open-vocabulary embedding dimension. Simultaneously, we project pretrained CLIP embeddings of a broad land-cover vocabulary (from $\mathbb{R}^{768}$ to $\mathbb{R}^{64}$). Pixel-level alignment is achieved directly in the embedding space by computing the cosine similarity between the predicted dense pixel embeddings and the projected text embeddings, without relying on a traditional cross-entropy loss over a fixed number of classes (Append.~\ref{sec:OVgeneration_suppmat_gemini}--\ref{sec:OVgeneration_suppmat_clustering}).

Because not all changes are relevant to a user's specific query, we strictly decouple semantic understanding from query-targeting. We introduce a Relevance Decoder that projects the multimodal embeddings into a binary spatial mask. This mask acts as an attention filter, highlighting only the specific instances, trajectories, or damage regions explicitly requested by the user, while the Embedding Decoder retains a holistic semantic understanding of the entire scene.

\subsection{Dataset Construction and Automated Query Generation}
\label{subsec:data_construction}
Training such a multi-task open-vocabulary model requires highly diverse, instruction-following Q/A data with perfectly aligned spatial supervision. We build a comprehensive dataset by aggregating three datasets that captures the heterogeneity of changes \citep{wang2026_eccv}: FSC-180k (0.2$\:$m GSD, \citep{Benidir_2025_CVPR}), HiUCD (0.1$\:$m GSD \citep{tian2020hiucdlargescaledataseturban}), SECOND-CC ($\approx 1$m GSD \citep{mmodalcc2025}). To bridge the gap between pixel-level annotations and rich conversational capabilities, we develop a hybrid data-generation pipeline combining automated spatial analysis with LLM-driven semantic enrichment (details in Appendix~\ref{sec:qa_generation_suppmat}):
\begin{itemize}[itemsep=2pt,left=0pt]
    \item \textbf{Generation of spatialized questions and answers:} A comprehensive set of diverse and complex questions is generated using the labels of the pre- and post-images within the reference datasets. The spatial and semantic difference between the corresponding bi-temporal masks over a predefined spatial grid (\textit{e.g.}, $3 \times 3$) allows us to extract change trajectories, calculate affected areas, count specific instances, and identify unchanged regions. This ensures strict, deterministic accuracy for quantitative visual question answering.
    \item \textbf{LLM-Driven vocabulary expansion:} To break free from generic class names, we prompt the Gemini API with mono-temporal images to extract highly descriptive open-vocabulary terms. These terms are clustered and mapped to our base nomenclature using CLIP embeddings. This LLM-based enrichment is twofold: it injects precise, natural language descriptions into the generated Q/A texts, and it populates our open-vocabulary masks with rich semantic targets.
    \item \textbf{Spatial supervision alignment:} Each generated Q/A pair is associated with four spatial tensors: a binary change mask, a closed-set semantic mask, an open-vocabulary mask (global level), and a query-specific, instance level, relevance mask, used to supervise the Relevance Decoder.
\end{itemize}

\subsection{Anti-Forgetting Regularization and End-to-End Training}
\label{subsec:anti_forgetting}
To mitigate the catastrophic forgetting of general VQA capabilities that occurs when fine-tuning our VLM on domain-specific data, we adopt an aggressive data mixing strategy. We construct a distinct regularization subset by specifically prompting Gemini to act as a general conversational agent. Gemini generates generic visual Q/A pairs based on images from our dataset, as well as from the street-view images of the ViewDelta dataset \citep{varghese2025viewdelta}. This ensures our model retains its ground-level, non-EO perspective, and its general image-based descriptive capabilities.

The entire architecture is trained end-to-end with module-specific learning rates: lower rates for the pretrained LLM backbone (this ensures full sentence generation instead of few uninformative words), and higher rates for the randomly initialized Image Decoder. The overall training objective is a weighted sum of four losses:
\begin{equation}
    \mathcal{L}_{\text{total}} = \lambda_{\text{txt}}\mathcal{L}_{\text{txt}} + \lambda_{\text{chg}}\mathcal{L}_{\text{chg}} + \lambda_{\text{OV}}\mathcal{L}_{\text{OV}} + 
    \lambda_{\text{rel}}\mathcal{L}_{\text{rel}}, \hspace{0.5cm}\text{where}
    \label{eq:loss}
\end{equation}
\begin{itemize}[itemsep=2pt,left=0pt]
    \item $\mathcal{L}_{\text{txt}}$ is the standard autoregressive cross-entropy loss for text generation.
    \item $\mathcal{L}_{\text{chg}}$ is computed against the ground-truth global binary change mask using a combination of binary cross-entropy (BCE) and Dice loss to mitigate spatial class imbalance.
    \item $\mathcal{L}_{\text{OV}}$ is the open-vocabulary loss, which maximizes the cosine similarity between the predicted $64$D pixel embeddings and the projected CLIP text embeddings of our Gemini-based expanded vocabulary.
    \item $\mathcal{L}_{\text{rel}}$ supervises the Relevance Decoder using the query-specific instance masks, leveraging focal BCE and Dice losses to ensure the model accurately spatially grounds the user's specific request. Both losses help address the extreme class imbalance caused by the small number of relevance pixels (Appendix~\ref{sec:app_loss_functions}).
\end{itemize}

\section{Experiments and Results}
\label{sec:experiments}
\newsavebox{\largesttable}
\savebox{\largesttable}{%
\begin{tabular}{ll cccccccc}
\toprule
\textbf{Dataset} & \textbf{Method} & \textbf{B-1} & \textbf{B-4} & \textbf{METEOR} & \textbf{ROUGE-L} & \textbf{CIDEr} & \textbf{SPICE} & \textbf{BERT-F1} \\
\midrule
\multirow{5}{*}{SECOND-CC} 
 & MModalCC \citep{mmodalcc2025} (w/o mask)      & 56.6 &  7.9 & 38.4 & 40.9 & 43.0 & 17.3 & 70.5 \\
 & \textcolor{gray}{MModalCC \citep{mmodalcc2025} (w/ SCanNet)} & \textcolor{gray}{69.1} & \textcolor{gray}{20.5} & \textcolor{gray}{53.9} & \textcolor{gray}{55.5} & \textcolor{gray}{85.7} & \textcolor{gray}{23.4} & \textcolor{gray}{78.4} \\
 & \textcolor{gray}{MModalCC \citep{mmodalcc2025} (w/ GT masks)}  & \textcolor{gray}{72.7} & \textcolor{gray}{23.7} & \textcolor{gray}{57.1} & \textcolor{gray}{58.3} & \textcolor{gray}{93.3} & \textcolor{gray}{24.9} & \textcolor{gray}{80.1} \\
 \cmidrule{2-9}
 & \textbf{\PIPELINE~(ours)}                    & 58.1 & 11.0 & 49.2 & 49.9 & 76.4 & 18.9 & 77.2 \\
 & \textbf{\PIPELINE~(ours)} (empty prompts)    & \textbf{63.0} & \textbf{13.6} & \textbf{53.6} & \textbf{52.2} & \textbf{83.5} & \textbf{19.8} & \textbf{81.1} \\
\midrule
\multirow{2}{*}{LEVIR-MCI} 
 & MCI \citep{liu2024change}                     & 75.7 & 29.5 & 66.3 & 66.6 & 118.0 & 25.0 & 84.0 \\
 & \textbf{\PIPELINE~(ours)}                    & \textbf{81.2} & \textbf{33.4} & \textbf{73.8} & \textbf{73.5} & \textbf{136.0} & \textbf{28.8} & \textbf{88.1} \\
\bottomrule
\end{tabular}
}
\pgfmathsetmacro{\tablescale}{\linewidth / \wd\largesttable}

\subsection{Experimental Setup}
\textbf{Evaluation metrics.} For textual generation, we report standard NLP metrics, with a particular focus on CIDEr and BERTScore-F1 \citep{anderson2016spicesemanticpropositionalimage,bertscore}. Since our LLM generates natural, conversational responses, these semantic metrics are better suited to capturing semantic similarity than rigid n-gram overlap metrics. Spatial predictions are evaluated using Binary IoU (IoU), mean IoU (mIoU), and Separated Kappa (SeK, \citep{yang2021second}).
\\
\textbf{Implementation details.} Our architecture is initialized from the VideoLLaMA3-7B checkpoint and trained end-to-end. Unless explicitly specified otherwise, all results for \PIPELINE~correspond to our model pretrained on our 3-dataset aggregation and the anti-forgetting dataset. The resulting checkpoint is then finetuned for each experiment, on the respective train set for each task. Detailed training hyperparameters, hardware setup, and computational costs are provided in Appendix \ref{sec:supmat_impl_details}.\vspace{-.7em}

\subsection{Spatial and Localization Tasks}\vspace{-.5em}
Our quantitative analysis of pixel-level predictions is twofold: spatial tasks (full-image segmentation) and localization tasks (anchoring attention on specific regions related to a query).

\begin{table}[htbp]
\centering
\scalebox{\tablescale}{
\begin{tabular}{l cccc ccc}
\toprule
& \multicolumn{4}{c}{\textbf{SECOND-CC}} & \multicolumn{3}{c}{\textbf{LEVIR-MCI}} \\
 \cmidrule(lr){2-5} \cmidrule(lr){6-8}
& \multicolumn{2}{c}{\cellcolor{CDspat} {BCD}} & \multicolumn{2}{c}{\cellcolor{CDspat} {SCD}} & \multicolumn{2}{c}{\cellcolor{CDspat} {BCD}} & \cellcolor{CDspat} {SCD} \\
\cmidrule(lr){2-3} \cmidrule(lr){4-5} \cmidrule(lr){6-7} \cmidrule(lr){8-8}
\textbf{Method} & IoU & F1 & mIoU & SeK & IoU & F1 & mIoU \\
\midrule
SCanNet \citep{ding2024joint} & 61.1 & 75.8 & 73.4 & \textbf{22.3} & - & - & - \\
Delta-LLaVA \citep{li2026decodingdeltaunifyingremote} & - & - & 69.7 & 19.2 & - & - & - \\
ChangeFormer \citep{bandara2022changeformer}  & - & - & - & - & 83.4 & 90.3 & - \\
CTMTNet \citep{10740028}  &  - & - & - & - & \textbf{85.4} & \textbf{91.7} & - \\
MCI \citep{liu2024change}     & - & - & - & - & - & - & 86.4 \\
\textbf{\PIPELINE~(ours)}    &  \textbf{64.6} & \textbf{78.8} & \textbf{78.5} & 21.4 & 81.9 & 89.7 & \textbf{89.4} \\
\bottomrule
\end{tabular}
}
\vspace{-.5em}
\caption{\textbf{Dense spatial prediction.} Metrics are grouped into binary CD (assessing the global presence of change) and semantic CD (evaluating multi-class land-cover transitions). ``-": the method has not been evaluated on such dataset and task in the original paper. Best results in \textbf{bold}.\vspace{-.5em}}
\label{tab:dense_spatial_perf}
\end{table}
\begin{figure}[htbp]
\centering
\resizebox{\linewidth}{!}{
        \input{figures/cdvqa.tex}
    }
    \vspace{-1em}
    \caption{\PIPELINE\ jointly provides spatial and narrative information for the visual-question-answering task (FSC-180k dataset). The answer comes with pre- and post- dense semantic masks, using the open vocabulary labels discovered from the labels available in the initial dataset.\vspace{-.5em}}
    \label{fig:cdvqa}
\end{figure}
\noindent \textbf{Spatial tasks: binary and semantic change detection.}
We evaluate the ability of the model to generate dense representations over the entire scene. \PIPELINE~demonstrates strong performance for both binary change detection (BCD) and semantic change detection (SCD). For semantic change detection metrics, we use an open-vocabulary-to-coarse-class mapping, derived from the concept-extraction annotations: each extracted concept is assigned to its most frequently associated coarse class. Metrics are computed on the coarse classes. On LEVIR-MCI, the high IoU and mIoU confirm that integrating a multimodal spatial decoding branch enhances spatial boundary delineation  (Tab.~\ref{tab:dense_spatial_perf}). The model also maintains spatial consistency on complex transitions (Fig.~\ref{fig:cdvqa}), yielding strong SepKappa scores on SECOND-CC.
\vspace{-.5em}
\paragraph{Open-vocabulary CD (OVCD).}
The main evaluation in the paper is qualitative (Fig.~\ref{fig:cdvqa} and~\ref{fig:ovcd}). It shows that the model discriminates concepts both spatially and semantically, including closely related ones, although this fine-grained discrimination occasionally produces redundant predictions for near-synonymous concepts (Fig.~\ref{fig:cdvqa}). We did not adopt the standard open-vocabulary protocol, which computes class-wise IoU on a restricted set of classes (annotated in existing datasets), because it is ill-suited to a vocabulary of $\sim$4,000 concepts. At this scale, each concept covers very few pixels: small boundary errors cause disproportionate IoU drops. Exact-match metrics also ignore semantic proximity: predicting a closely related concept is penalized as heavily as a genuiney wrong one. Towards quantitative assessment, Appendix~\ref{sec:OVCD_quanti_supmat} evaluates our model on 5 meta-concepts held out from training. Unlike standard OVCD setups where target classes are learned at test time (only the dataset is unseen), here the held-out concepts are completely removed from training and no target class list is provided during inference. Predictions for these concepts are bound to fall on visually similar known concepts. This is validated by our experiments (Fig.~\ref{fig:ovcd_50_confusions}, \ref{fig:ovcd_100_confusions}), which show satisfactory results for popular classes and failure cases for more peculiar concepts.

\begin{table*}[t!]
\centering
\scalebox{\tablescale}{
\begin{tabular}{l cccc cccc}
\toprule
\multirow{3}{*}{\textbf{Method}} & \multicolumn{4}{c}{\textbf{QAG-360K}} & \multicolumn{4}{c}{\textbf{CDVQA}} \\
\cmidrule(lr){2-5} \cmidrule(lr){6-9}
& \multicolumn{2}{c}{\cellcolor{CDloc}{\textbf{CVG}}}& \multicolumn{2}{c}{\textbf{\cellcolor{CDnar}{Textual answer}}}  & \multicolumn{2}{c}{\textbf{\cellcolor{CDnar}{Test set 1 (Text)}}} & \multicolumn{2}{c}{\textbf{\cellcolor{CDnar}{Test set 2 (Text)}}} \\
\cmidrule(lr){2-3} \cmidrule(lr){4-5} \cmidrule(lr){6-7} \cmidrule(lr){8-9}
 & mIoU & oIoU& AA & OA & AA & OA & AA & OA \\
\midrule
CDVQA \citep{yuan2022cdvqa}& 17.7 & 29.3 & 62.5 & 68.6  & 55.3 & 65.9 & 55.4 & 61.1 \\
SOBA \citep{wang2024earthvqa} & 32.7 & 41.8 & 66.3 & 72.0 & 60.3 & 69.2 & 60.3 & 64.8 \\
VisTA \citep{li2024changedquestionansweringgrounding}& 44.9 & 62.1 & \textbf{73.0} & \textbf{77.4}  & \textbf{65.9} & 73.1 & 65.9 & 68.5 \\
\midrule
\textbf{\PIPELINE~(ours)}& \textbf{54.9} & \textbf{67.2} & 67.2 & 72.2 & 38.3  & \textbf{74.8} & \textbf{67.0} & \textbf{69.7} \\
\bottomrule
\end{tabular}
}
\vspace{-.5em}
\caption{\textbf{Visual question answering performance.} We report \textcolor{CDnar}{\textbf{narrative}} text generation metrics (Average Accuracy -- AA,  and Overall Accuracy -- OA) alongside \textcolor{CDloc}{\textbf{localization}} visual grounding metrics (mIoU and oIoU) on QAG-360K. For CDVQA, evaluation focuses on textual answers.\vspace{-.3em}}
\label{tab:vqa_results}
\end{table*}
\begin{table*}[t!]
\centering
\scalebox{\tablescale}{
\begin{tabular}{l cccccc}
\toprule
\multirow{5}{*}{\textbf{Method}} & \multicolumn{4}{c}{\textbf{DVL-Suite}} & \multicolumn{2}{c}{\textbf{Delta-SECOND}}\\
\cmidrule(lr){2-5} \cmidrule(lr){6-7}
& \cellcolor{CDloc}{\textbf{Localization}} & \multicolumn{5}{c}{\cellcolor{CDnar}{\textbf{Narrative }}}  \\
\cmidrule(lr){2-2} \cmidrule(lr){3-7}
& \textbf{RCD }& \textbf{BCA-QA} & \textbf{BCA-QA} & \textbf{BCA-Report} & \multicolumn{2}{c}{\textbf{H-CIC}} \\
&(IoU)&\shortstack{\textbf{Single}\\ \textbf{choice} (Acc)}&\shortstack{\textbf{Multi}\\ \textbf{choice} (Acc)}&(GPT-Eval)&\shortstack{\textbf{Single}\\ \textbf{choice} (Acc)}&\shortstack{\textbf{Multi}\\ \textbf{choice} (Acc)}\\
\midrule
GPT4.1~\citep{openai2025gpt41mini} & - & 66.1 & 39.7 & 3.02 & 60.2 & 31.4 \\
GPT4o~\citep{openai2024gpt4o} & - & 63.3 & 19.3 & 2.96 & 57.7 & 30.8 \\
Gemini 2.5 Flash~\citep{google2025gemini25flash} & - & 46.3 & 15.8 & 2.90 & 61.7 & 31.0 \\
\midrule
EarthDial \citep{soni2025earthdial} & - & 62.2 & 20.3 & 1.10 & - & - \\
ChangeMamba \citep{chen2024changemamba}& 32.4 & - & - & - & - & - \\
DVLChat 7B\citep{xuan2025dynamicvl}& 29.1 & 64.9 & 21.3 & 3.47 & - & - \\
Earth-OneVision \citep{cai2026earthonevision} & - & 68.6 & 50.6 & - & - & - \\
LISA~\citep{lai2024lisareasoningsegmentationlarge} & 13.9 & - & - & - & 50.8 & 37.8 \\
LISAT~\citep{quenum2026lisat} & - & - & - & - & 57.7 & 39.9 \\
Delta-LLaVA~\citep{li2026decodingdeltaunifyingremote} & - & - & - & - & 64.2 & 43.4 \\
\midrule
\textbf{\PIPELINE~(ours)}& \textbf{34.7} & \textbf{83.6} & \textbf{62.9} & \textbf{3.81} & \textbf{90.9} & \textbf{44.7}  \\
\bottomrule
\end{tabular}
}
\vspace{-.5em}
\caption{\textbf{Quantitative results on DVL-Suite}~\citep{xuan2025dynamicvl} \textbf{and Delta-SECOND}~\citep{li2026decodingdeltaunifyingremote}. Performance is evaluated across spatial localization (Referring Change Detection), requiring dense mask prediction, and text-only narrative tasks (Basic Change Analysis: BCA-QA + BCA-Report, and Change Identification and Classification: H-CIC). Results of competing methods are reported from the original benchmark papers.\vspace{-1.5em}}
\label{tab:dvl_results}
\end{table*}
\vspace{-.3em}
\noindent \textbf{Localization tasks: grounding and referring.}
We assess the model's capacity to anchor its visual attention based on a textual prompt. For visual grounding (evaluated on QAG-360K \citep{li2024changedquestionansweringgrounding}, Tab.~\ref{tab:vqa_results}) and referring change detection (evaluated on DVL-Suite \citep{xuan2025dynamicvl}, Tab.~\ref{tab:dvl_results}), we rely on our Relevance Decoder. Unlike global change maps, the generated relevance mask isolates the exact area corresponding to the user's natural language query. On our pretraining set, \PIPELINE~achieves a mask IoU of $86.1\%$ and an F1-score of $92.5\%$. Since queried targets usually cover a small fraction of the scene, we evaluate across all decision thresholds to compute the ROC Area Under Curve (AUC). The relevance head achieves an AUC of $71.1\%$, illustrating its capacity to isolate targeted queries from complex backgrounds under highly skewed spatial distributions.
\vspace{-.3em}

\begin{table*}[htbp]
\centering
\resizebox{\linewidth}{!}{
\begin{tabular}{ll cccccccc}
\toprule
\rowcolor{CDnar}\textbf{Dataset} & \textbf{Method} & \textbf{B-1} & \textbf{B-4} & \textbf{METEOR} & \textbf{ROUGE-L} & \textbf{CIDEr} & \textbf{SPICE} & \textbf{BERT-F1} \\
\midrule
\multirow{5}{*}{SECOND-CC} 
 & MModalCC \citep{mmodalcc2025} (w/o mask)      & 56.6 &  7.9 & 38.4 & 40.9 & 43.0 & 17.3 & 70.5 \\
 & \textcolor{gray}{MModalCC \citep{mmodalcc2025} (w/ SCanNet)} & \textcolor{gray}{69.1} & \textcolor{gray}{20.5} & \textcolor{gray}{53.9} & \textcolor{gray}{55.5} & \textcolor{gray}{85.7} & \textcolor{gray}{23.4} & \textcolor{gray}{78.4} \\
 & \textcolor{gray}{MModalCC \citep{mmodalcc2025} (w/ GT masks)}  & \textcolor{gray}{72.7} & \textcolor{gray}{23.7} & \textcolor{gray}{57.1} & \textcolor{gray}{58.3} & \textcolor{gray}{93.3} & \textcolor{gray}{24.9} & \textcolor{gray}{80.1} \\
 \cmidrule{2-9}
 & VideoLLaMA3~\citep{videollama3} & 57.4 & 6.1 & 40.9 & 38.4 & 31.5 & 12.7 & 74.1 \\
 & \textbf{\PIPELINE~(ours)}                    & 58.1 & 11.0 & 49.2 & 49.9 & 76.4 & 18.9 & 77.2 \\
 & \textbf{\PIPELINE~(ours)} -- prompt-free    & \textbf{63.0} & \textbf{13.6} & \textbf{53.6} & \textbf{52.2} & \textbf{83.5} & \textbf{19.8} & \textbf{81.1} \\
\midrule
\multirow{2}{*}{LEVIR-MCI} 
 & MCI \citep{liu2024change}                     & 75.7 & 29.5 & 66.3 & 66.6 & 118.0 & 25.0 & 84.0 \\
 & \textbf{\PIPELINE~(ours)}  -- prompt-free                    & \textbf{81.2} & \textbf{33.4} & \textbf{73.8} & \textbf{73.5} & \textbf{136.0} & \textbf{28.8} & \textbf{88.1} \\
\bottomrule
\end{tabular}
}
\caption{\textbf{Change captioning performance. }Higher values always indicate better performance. The best results (among methods relying solely on VHR images) are highlighted in \textbf{bold}. Grayed-out rows represent models that explicitly require reference semantic segmentation masks as side inputs.\vspace{-1em}}
\label{tab:change_captioning_results}
\end{table*}

\subsection{Narrative Tasks}

\paragraph{Change captioning (CC).}
We evaluate captioning on LEVIR-MCI \citep{liu2024change} and SECOND-CC \citep{mmodalcc2025}. For LEVIR-MCI, we employ a prompt-free setting (empty strings) during fine-tuning. For SECOND-CC, we evaluate both the standard setting and a prompt-free fine-tuning setting. As shown in Tab.~\ref{tab:change_captioning_results}, \PIPELINE~consistently outperforms MCI~\citep{liu2024change}. We achieve significantly higher METEOR and CIDEr scores, confirming that our continuous OV training leverages a wider vocabulary. To quantify this, we measure lexical diversity \citep{guo2025benchmarkinglinguisticdiversitylarge}: \PIPELINE~achieves 0.26 on SECOND-CC (vs. 0.14 for MModalCC), breaking free from rigid captioning templates. The narrower gap on LEVIR-MCI (0.21 vs 0.19) may be explained by its more restricted thematic scope and its absence from the pretraining data.\vspace{-.5em}

\paragraph{Visual question answering (VQA).}
Beyond captioning, we evaluate our method on QAG-360K, CDVQA \citep{yuan2022cdvqa} (Tab.~\ref{tab:vqa_results}), DVL-Suite, and Delta-SECOND~\citep{li2026decodingdeltaunifyingremote} (Tab.~\ref{tab:dvl_results}). \PIPELINE~demonstrates competitive results on CDVQA and QAG-360K. On QAG-360K, it performs well in both textual reasoning and spatial grounding, validating our dual-decoder architecture. Interestingly, short-answer VQA presents a challenge for pretrained LLMs, which exhibit a verbosity bias. Adapting these conversational models to output short answers requires careful optimization, such as gradient accumulation, to suppress extra tokens that heavily penalize exact-match metrics. On DVL-Suite and Delta-SECOND (Tab.~\ref{tab:dvl_results}), \PIPELINE~shows solid results across diverse textual formats. It accurately discriminates options in multiple-choice questions (DVL Choice, Delta-SECOND) and successfully anchors complex descriptions into precise relevance masks (RCD). 
On H-CIC task of Delta-SECOND, proprietary VLMs (GPT-4.1, GPT-4o, Gemini 2.5 Flash) stay below 62\% single-choice and 32\% multi-choice accuracy, far behind LOSCAR (90.9\% / 44.7\%).
However, the DVL-Report task highlights the inherent complexity of open-ended narrative generation. Synthesizing a comprehensive report requires the model to autonomously determine the hierarchy and level of detail of concurrent transitions. This highly unconstrained generation remains difficult to evaluate: numerous structural variations can validly describe the same scene.
\vspace{-.5em}

\subsection{Ablation Study}
\paragraph{Pretraining impact.}  
For \textbf{spatial prediction} and \textbf{localization} tasks, pretraining our model consistently improves its performances (Tab.~\ref{tab:ablation_pretraining}): we observe slight improvement on BCD and RCD and a large gain in CVG (+6.6~points). 
Regarding \textbf{narrative} tasks, the results are mixed, depending on the task complexity. On complex scenarios, such as the DVL-Suite multi-choice evaluation, the pretrained model exhibits a substantial improvement (53.3\% to 62.9\%). Conversely, we observe a small performance drop on simpler, highly constrained tasks, requiring short answers (single-choice accuracy: 84.2\% to 83.6\%) as well as QAG-360K text answers. This behavior aligns with our design: our pretraining regime encourages the generation of descriptive, full-sentence narratives which may make the model less specialized to outputting terse, rigid outputs. These results suggest that, rather than being specialized for straightforward, dataset-specific formats, the pretrained model retains greater flexibility when responding to ambiguous and complex queries.

\begin{table*}[htbp]
\centering
\scalebox{\tablescale}{
\begin{tabular}{l c cc ccc}
\toprule
\multirow{4}{*}{\textbf{\PIPELINE\ setup}} & \multicolumn{1}{c}{\cellcolor{CDspat}\textbf{Spatial}} & \multicolumn{2}{c}{\cellcolor{CDloc}\textbf{Localization}} & \multicolumn{3}{c}{\cellcolor{CDnar}\textbf{Narrative}} \\
\cmidrule(lr){2-2} \cmidrule(lr){3-4} \cmidrule(lr){5-7}
& LEVIR-MCI & QAG-360K & DVL-Suite & QAG-360K & CDVQA & DVL-Suite   \\
& \textbf{BCD}  & \textbf{CVG}  & \textbf{RCD} & \textbf{Text. Ans.}  & \textbf{Test Set 1}  & \textbf{BCA-QA}  \\
& (IoU) & (mIoU) & (IoU) & (OA) & (OA) & Single / Multi choice (Acc) \\
\midrule
w/o pretraining & 80.8 & 48.3 & 33.9 & \textbf{74.4} & 74.2 & \textbf{84.2} / 53.3 \\
 w/ pretraining & \textbf{81.9} & \textbf{54.9} & \textbf{34.7} & 72.2  & \textbf{74.8} & 83.6 / \textbf{62.9}   \\
\bottomrule
\end{tabular}
}\vspace{-.5em}
\caption{\textbf{Impact of the pretraining step.} We compare our model trained from scratch on the downstream tasks (w/o pretraining) with the full pipeline utilizing our pretraining scheme (see Sec.~\ref{subsec:data_construction}).\vspace{-.5em}}
\label{tab:ablation_pretraining}
\end{table*}

\paragraph{Architecture design.} Removing any of the task-specific decoders (Relevance, Change, Semantic)  disables their corresponding downstream output (Tab.~\ref{tab:ablation}). Removing one branch leads to a noticeable performance drop across the remaining tasks. For instance, removing the Relevance Decoder decreases SCD mIoU from 78.5 to 72.7. This confirms that the relevance branch helps bridge textual prompts and spatial layout, helping the model to link natural language land-cover concepts to their dense semantic embeddings. Omitting the open-vocabulary expansion yields only marginal changes in spatial metrics, but leads to a slight drop in narrative quality. The impact of the anti-forgetting strategy is inherently difficult to quantify using standard, task-specific benchmarks. Discarding this strategy does not necessarily decrease specialized metrics. It can even artificially inflate them, as the model becomes more specialized to narrow domain distributions at the potential cost of retaining broader knowledge. Its contribution lies in the preservation of the model's ability to provide structured paragraphs and to accurately respond to out-of-domain or unconstrained visual questions, which are relevant to broader practical use cases.
\begin{table*}[htbp]
\centering
\scalebox{\tablescale}{
\begin{tabular}{l cc c c}
\toprule
\multirow{4}{*}{\textbf{Ablated component}} & \multicolumn{2}{c}{\cellcolor{CDspat}\textbf{Spatial prediction}}  & \cellcolor{CDloc}\textbf{Localization} & \cellcolor{CDnar}\textbf{Narrative} \\
\cmidrule(lr){2-3} \cmidrule(lr){4-4} \cmidrule(lr){5-5}
& \multicolumn{2}{c}{SECOND-CC} & SECOND-CC & SECOND-CC \\ 
& \textbf{BCD} & \textbf{SCD} &  \textbf{RCD} & \textbf{CC}  \\
& (IoU) & (mIoU)& (Relevance IoU) & (CIDEr)  \\
\midrule
\textbf{Full Model (\PIPELINE)} & \textbf{64.6} & \textbf{78.5}  & 72.3 & \textbf{83.5} \\
\midrule
w/o LLM head                  & 63.2 & 74.1  & 51.2 & \xmark \\
w/o Relevance Decoder         & 60.3  & 72.7  & \xmark & 80.4\\
w/o Change Decoder            &  \xmark  & 71.2  & 65.7 & 81.8 \\
w/o Semantic Decoder          &  61.4 &  \xmark& 69.6 & 81.5  \\
w/o Open-vocabulary expansion & 64.4 & 77.6  & \textbf{72.4} & 83.1 \\
\bottomrule
\end{tabular}
}
\vspace{-.5em}
\caption{\textbf{Ablation study of key architectural components.} We report the intersection over union (IoU or mIoU) for spatial/localization tasks and CIDEr for narrative generation. The \xmark~symbol indicates that the specific task cannot be performed when the corresponding component is discarded.}
\label{tab:ablation}
\end{table*}

\paragraph{Modality fusion mechanism.}  \PIPELINE~fuses text and visual features through cross-attention between visual features and the full sequence of last-layer LLM hidden states. This is a critical operation for unifying tasks and combining forms of supervision. We compared our core fusion mechanism to two other alternatives: (i) \textit{mean-pooling}: a simple mean-pooling fusion of visual features and last-layer LLM hidden states and, (ii) \textit{no fusion}: visual features alone as spatial-decoder inputs (Tab.~\ref{tab:ablation_fusion}). Using cross-attention substantially improves the localization and narrative tasks (+10-15$\:$pts), which depend on the textual input to specify what the model must do. The gain is marginal (1-2$\:$pts) for the spatial tasks, which rely mostly on the visual input.
\begin{table*}[htbp]
\centering
\scalebox{\tablescale}{
\begin{tabular}{l cc c c}
\toprule
\multirow{4}{*}{\textbf{Fusion mechanism}} & \multicolumn{2}{c}{\cellcolor{CDspat}\textbf{Spatial prediction}}  & \cellcolor{CDloc}\textbf{Localization} & \cellcolor{CDnar}\textbf{Narrative} \\
\cmidrule(lr){2-3} \cmidrule(lr){4-4} \cmidrule(lr){5-5}
& \multicolumn{2}{c}{SECOND-CC} & SECOND-CC & SECOND-CC \\ 
& \textbf{BCD} & \textbf{SCD} &  \textbf{RCD} & \textbf{CC}  \\
& (IoU) & (mIoU)& (Relevance IoU) & (CIDEr)  \\
\midrule
\textbf{Cross-attention (\PIPELINE)} & \textbf{64.6} & \textbf{78.5}  & \textbf{72.3} & \textbf{83.5}\\
\midrule
Mean-pooling                  & 62.4 & 76.8 & 61.2 & 67.8 \\
No fusion                     & 61.8 & 76.5 & 34.4 & 56.3 \\
\bottomrule
\end{tabular}
}
\vspace{-.5em}
\caption{\textbf{Ablation study of the modality fusion mechanism.} We compare our cross-attention fusion against mean-pooling fusion and no fusion. We report the intersection over union (IoU or mIoU) for spatial/localization tasks, and CIDEr for narrative generation.\vspace{-.5em}}
\label{tab:ablation_fusion}
\end{table*}

\section{Conclusion}
\label{sec:conclusion}
\vspace{-.5em}
We propose a framework that encompasses the main change detection paradigms for change detection in bi-temporal remote sensing imagery. \PIPELINE~leverages the capabilities of recent LLM and VLM backbones and combines them with a new image decoder to generate both dense spatial predictions and textual outputs. Experiments show the versatility and performance of our framework across six tasks. Although \PIPELINE~demonstrates broad versatility, it exhibits certain limitations in terms of spatial precision. Compared with dedicated, task-specific segmentation networks, the generated semantic masks can be somewhat coarse. Similarly, the relevance masks and the localization of unseen classes currently lack fine-grained boundary sharpness. Nevertheless, \PIPELINE~exhibits broader multi-task  and interactive capabilities than traditional task-specific models. By seamlessly bridging dense spatial prediction and complex multimodal understanding, this framework paves the way for a fully unified approach to remote sensing change detection.

\newpage

\subsection*{AI use statement}

We used generative AI tools (Gemini) to extract open-vocabulary concepts from remote sensing images (Sec.~\ref{subsec:data_construction}) and to construct the anti-forgetting question-answer dataset (Sec.~\ref{subsec:anti_forgetting}).

We used generative AI tools to polish writing.
We did not use generative AI tools as an help for developing theoretical models or conceptual frameworks, proposing or refining hypotheses, designing or providing feedback on research methodology or experiments, implementing methods, supporting qualitative and thematic data analysis, interpreting results.

\subsection*{Ethics Statement}
This work uses only publicly available Earth observation datasets (FSC-180k, LEVIR-MCI, SECOND-CC, ViewDelta). It does not involve human subjects, personal data, or crowdsourced annotation. Very high resolution aerial images were acquired at a spatial resolution ($>$ 0.2$\,$m) that does not enable identification of individuals. Similarly to  other change detection workflows, \PIPELINE's~learned representations could in principle be applied to dual-use tasks such as surveillance or military reconnaissance purposes. Our dataset, model weights, and code are available
here: \href{https://yb23.github.io/projects/cywta/}{https://yb23.github.io/projects/cywta/}.

\subsection*{Reproducibility Statement}
To ensure the full reproducibility of our work, we have thoroughly documented our methodology throughout the main text and supplementary material. The complete architectural details of our spatial Image Decoder, including the cross-attention fusion and the multi-branch U-Net topology, are illustrated and described in Section~\ref{sec:spat_grounding} and Appendix~\ref{sec:supmat_image_decoder}. Comprehensive training details (encompassing differential learning rates, hardware setup, and computational costs) are provided in Appendix \ref{sec:supmat_impl_details}. Furthermore, the exact procedure used to construct our open-vocabulary dataset, including concepts extraction via the Gemini API, prompt designs, NLP normalization, and semantic clustering, is fully detailed in Section~\ref{subsec:data_construction}, Section~\ref{subsec:anti_forgetting}, and Appendix \ref{sec:OVgeneration_suppmat}. To facilitate future research and verify our claims, the complete source code, pre-trained model checkpoints, and our newly generated dataset are available
here: \href{https://yb23.github.io/projects/cywta/}{https://yb23.github.io/projects/cywta/}.

\subsection*{Acknowledgements} 
This work was granted access to the HPC resources of IDRIS under the allocations AD011014690R2, AD011014690R3 and AD011014286R2 made by GENCI.

\bibliography{iclr2027_conference}

@String(CVPR  = {IEEE Conf. Comput. Vis. Pattern Recog.})

@String(ICCV  = {Int. Conf. Comput. Vis.})

@String(ECCV  = {Eur. Conf. Comput. Vis.})

@String(NeurIPS = {Adv. Neural Inform. Process. Syst.})

@String(ICLR  = {Int. Conf. Learn. Represent.})

@String(AAAI  = {AAAI})

@String(CVPR  = {CVPR})

@String(ICCV  = {ICCV})

@String(ECCV  = {ECCV})

@String(NeurIPS = {NeurIPS})

@String(ICLR  = {ICLR})

@article{ZHU2022113266,
    title = {{Remote sensing of land change: A multifaceted perspective}},
    journal = {Remote Sensing of Environment},
    author = {Zhe Zhu and Shi Qiu and Su Ye},
    volume = {282},
    pages = {113266},
    year = {2022}
}

@inproceedings{corley2024change,
    title={A Change Detection Reality Check},
    author={Corley, Isaac and Robinson, Caleb and Ortiz, Anthony},
    booktitle={ICLR},
    year={2024}
}

@inproceedings{lai2024lisareasoningsegmentationlarge,
    title={{LISA}: Reasoning Segmentation via Large Language Model}, 
    author={Xin Lai and Zhuotao Tian and Yukang Chen and Yanwei Li and Yuhui Yuan and Shu Liu and Jiaya Jia},
    year={2024},
    booktitle={CVPR},
}

@inproceedings{zhang2026unichangeunifyingchangedetection,
    title={{Uni{C}hange: Unifying Change Detection with Multimodal Large Language Model}}, 
    author={Xu Zhang and Danyang Li and Xiaohang Dong and Tianhao Wu and Hualong Yu and Jianye Wang and Qicheng Li and Xiang Li},
    year={2026},
    booktitle={CVPR}
}

@InProceedings{Benidir_2025_CVPR,
    author    = {Benidir, Yanis and Gonthier, Nicolas and Mallet, Clement},
    title     = {The Change You Want To Detect: Semantic Change Detection In {E}arth Observation With Hybrid Data Generation},
    booktitle = {CVPR},
    year      = {2025}
}

@InProceedings{Zang_2025_CVPR,
    author    = {Zang, Qi and Zhao, Dong and Wang, Shuang and Quan, Dou and Zhong, Zhun},
    title     = {Feature Spectrum Learning for Remote Sensing Change Detection},
    booktitle = {CVPR},
    year      = {2025}
}

@InProceedings{wang2024earthvqa, 
    title={{EarthVQA: Towards Queryable Earth via Relational Reasoning-Based Remote Sensing Visual Question Answering}},
    booktitle = {AAAI},
    author={Wang, Junjue and Zheng, Zhuo and Chen, Zihang and Ma, Ailong and Zhong, Yanfei}, 
    year={2024}, 
}

@article{GONTHIER2026105278,
    title = {{Operational change detection for geographical information: Overview and challenges}},
    journal = {International Journal of Applied Earth Observation and Geoinformation},
    volume = {149},
    year = {2026},
    author = {Nicolas Gonthier}
}

@inproceedings{li2025segearthov,
  title={{SegEarth-OV}: Towards training-free open-vocabulary segmentation for remote sensing images},
  author={Li, Kaiyu and Liu, Ruixun and Cao, Xiangyong and Bai, Xueru and Zhou, Feng and Meng, Deyu and Wang, Zhi},
  booktitle={CVPR},
  year={2025}
}

@InProceedings{zheng2024segmentchange,
    title={{Segment Any Change}}, 
    author={Zhuo Zheng and Yanfei Zhong and Liangpei Zhang and Stefano Ermon},
    year={2024},
    booktitle={NeurIPS},
}

@article{zhu2025univcd,
    title={Uni{VCD}: A New Method for Unsupervised Change Detection in the Open-Vocabulary Era}, 
    author={Ziqiang Zhu and Bowei Yang},
    year={2025},
    journal={arXiv:2512.13089} 
}

@InProceedings{Bernhard_2023_ICCV,
    author    = {Bernhard, Maximilian and Strau{\ss}, Niklas and Schubert, Matthias},
    title     = {{MapFormer: Boosting Change Detection by Using Pre-change Information}},
    booktitle = {ICCV},
    year      = {2023}
}

@InProceedings{Zheng_2023_ICCV,
    author    = {Zheng, Zhuo and Tian, Shiqi and Ma, Ailong and Zhang, Liangpei and Zhong, Yanfei},
    title     = {Scalable Multi-Temporal Remote Sensing Change Data Generation via Simulating Stochastic Change Process},
    booktitle = {ICCV},
    year      = {2023}
}

@InProceedings{Korkmaz_2026_WACV,
    author    = {Korkmaz, Yilmaz and Paranjape, Jay N. and de Melo, Celso M. and Patel, Vishal M.},
    title     = {Referring Change Detection in Remote Sensing Imagery},
    booktitle = {WACV},
    year      = {2026}
}

@InProceedings{Madani_2026_WACV,
    author    = {Madani, Seyedehanita and Chellappa, Rama and Patel, Vishal M.},
    title     = {{DiffRegCD}: Integrated Registration and Change Detection with Diffusion Features},
    booktitle = {WACV},
    year      = {2026}
}

@ARTICLE{10305516,
    author={Chang, Shizhen and Ghamisi, Pedram},
    journal={IEEE Transactions on Image Processing}, 
    title={{Changes to Captions: An Attentive Network for Remote Sensing Change Captioning}}, 
    year={2023},
    volume={32},
    pages={6047-6060}
}

@inproceedings{muhtar2024lhrs,
    title={{LHRS-Bot}: Empowering Remote Sensing with {VGI}-Enhanced Large Multimodal Language Model},
    author={Muhtar, Dilxat and Li, Zhenshi and Xiao, P.},
    booktitle={ECCV},
    year={2024}
}

@ARTICLE{SLIC,
    author={Achanta, Radhakrishna and Shaji, Appu and Smith, Kevin and Lucchi, Aurelien and Fua, Pascal and Süsstrunk, S.},
    journal={IEEE Transactions on Pattern Analysis and Machine Intelligence}, 
    title={{SLIC Superpixels Compared to State-of-the-art Superpixel Methods}}, 
    year={2012},
    volume={34},
    pages={2274-2282}
}

@ARTICLE{10019593,
    author={Wu, Chen and Du, Bo and Zhang, Liangpei},
    journal={IEEE Transactions on Pattern Analysis and Machine Intelligence}, 
    title={Fully Convolutional Change Detection Framework With Generative Adversarial Network for Unsupervised, Weakly Supervised and Regional Supervised Change Detection}, 
    year={2023},
    volume={45},
    pages={9774-9788}
}

@ARTICLE{11029181,
    author={Pang, Youwei and Zhao, Xiaoqi and Zhang, Lihe and Lu, Huchuan},
    journal={IEEE Transactions on Pattern Analysis and Machine Intelligence}, 
    title={{ComPtr: Toward Diverse Bi-Source Dense Prediction Tasks via a Simple Yet General Complementary Transformer}}, 
    year={2025},
    volume={47},
    pages={8613-8629}
}

@inproceedings{irvin2024teochat,
    title={TEOChat: A Large Vision-Language Assistant for Temporal Earth Observation Data},
    author={Irvin, Jeremy Andrew and Liu, Emily Ruoyu and Chen, Joyce Chuyi and Dormoy, Ines and Kim, Jinyoung and Khanna, Samar and Zheng, Zhuo and Ermon, Stefano},
    booktitle={ICLR},
    year={2025}
}

@inproceedings{kuckreja2024geochat,
    title={{GeoChat: Grounded Large Vision-Language Model for Remote Sensing}},
    author={Kuckreja, Kartikeya and others},
    booktitle={CVPR},
    year={2024}
}

@article{pang2024h2rsvlm,
    title={{H2RSVLM}: Towards Helpful and Honest Remote Sensing Large Vision Language Model},
    author={Chao Pang and Jiang Wu and Jiayu Li and Yi Liu and  Jiaxing Sun and Weijia Li and Xingxing Weng and Shuai Wang and Litong Feng and Gui-Song Xia and Conghui He},
    journal={arXiv:2403.20213},
    year={2024}
}

@article{cai2025satcap,
    title={{Change Captioning in Remote Sensing: Evolution to SAT-Cap -- A Single-Stage Transformer Approach}},
    author={Yuduo Wang and Weikang Yu and Pedram Ghamisi},
    journal={arXiv:2501.08114},
    year={2025}
}

@inproceedings{soni2025earthdial,
    title={Earth{D}ial: Turning multi-sensory {E}arth {O}bservations to interactive dialogues},
    author={Soni, Sagar and Dudhane, Akshay and Debary, Hiyam and Fiaz, Mustansar and Munir, Muhammad Akhtar and Danish, Muhammad Sohail and Fraccaro, Paolo and Watson, Campbell D and Klein, Levente J and Khan, Fahad Shahbaz and Khan, Salman},
    booktitle={CVPR},
    year={2025}
}

@ARTICLE{levircc,
    author={Liu, Chenyang and Zhao, Rui and Chen, Hao and Zou, Zhengxia and Shi, Zhenwei},
    journal={IEEE Transactions on Geoscience and Remote Sensing}, 
    title={Remote Sensing Image Change Captioning With Dual-Branch Transformers: A New Method and a Large Scale Dataset}, 
    year={2022},
    volume={60},
    pages={1-20}
}

@inproceedings{xuan2025dynamicvl,
  title={Dynamic{VL}: Benchmarking Multimodal Large Language Models for Dynamic City Understanding},
  author={Xuan, Weihao and Wang, Junjue and Qi, Heli and Chen, Zihang and Zheng, Zhuo and Zhong, Yanfei and Xia, Junshi and Yokoya, Naoto},
  booktitle={NeurIPS},
  year={2025}
}

@inproceedings{li2025dynamicearth,
    title={Dynamic{E}arth: How far are we from open-vocabulary change detection?},
    author={Li, Kaiyu and Cao, Xiangyong and Deng, Yupeng and Pang, Chao and Xin, Zepeng and Qiao, Hui and Gong, Tieliang and Meng, Deyu and Wang, Zhi},
    booktitle={AAAI},
    year={2026}
}

@article{wang2025lgcd,
    title={{LG-CD}: Enhancing Language-Guided Change Detection through {SAM}2 Adaptation},
    author={Yixiao Liu and Yizhou Yang and Jinwen Li and Jun Tao and Ruoyu Li and Xiangkun Wang and Min Zhu and  Junlong Cheng},
    journal={arXiv:2509.21894},
    year={2025}
}

@InProceedings{Change3D,
    author    = {Zhu, Duowang and Huang, Xiaohu and Huang, Haiyan and Zhou, Hao and Shao, Zhenfeng},
    title     = {Change3{D}: Revisiting Change Detection and Captioning from A Video Modeling Perspective},
    booktitle = {CVPR},
    year      = {2025}
}

@article{videollama3,
    title={{VideoLLaMA 3}: Frontier Multimodal Foundation Models for Image and Video Understanding},
    author={Zhang, Boqiang and Li, Kehan and Cheng, Zesen and Hu, Zhiqiang and Yuan, Yuqian and Chen, Guanzheng and Leng, Sicong and Jiang, Yuming and Zhang, Hang and Li, Xin and Jin, Peng and Zhang, Wenqi and Wang, Fan and Bing, Lidong and Zhao, Deli},
    journal={arXiv:2501.13106},
    year={2025}
}

@inproceedings{anderson2016spicesemanticpropositionalimage,
    title={{SPICE}: Semantic Propositional Image Caption Evaluation}, 
    author={Peter Anderson and Basura Fernando and Mark Johnson and Stephen Gould},
    year={2016},
    booktitle={ECCV}
}

@inproceedings{bertscore,
    title={{BERTS}core: Evaluating Text Generation with {BERT}}, 
    author={Tianyi Zhang and Varsha Kishore and Felix Wu and Kilian Weinberger and Yoav Artzi},
    year={2020},
    booktitle={ICLR}
}

@inproceedings{llava,
    author = {Liu, Haotian and Li, Chunyuan and Wu, Qingyang and Lee, Yong Jae},
    booktitle = {NeurIPS},
    title = {Visual Instruction Tuning},
    year = {2023}
}

@article{damonlpsg2023videollama,
    author = {Zhang, Hang and Li, Xin and Bing, Lidong},
    title = {Video-{LL}a{MA}: An Instruction-tuned Audio-Visual Language Model for Video Understanding},
    year = 2023,
    journal = {arXiv:2306.02858}
}

@article{zhang2023nextchat,
    title={{NExT-Chat: An LMM for Chat, Detection and Segmentation}},
    author={Ao Zhang and Wei Ji and Tat-Seng Chua},
    year={2023},
    journal={arXiv:2311.04498}
}

@article{Qwen-VL,
    title={{Qwen-VL: A Versatile Vision-Language Model for Understanding, Localization, Text Reading, and Beyond}},
    author={Bai, Jinze and Bai, Shuai and Yang, Shusheng and Wang, Shijie and Tan, Sinan and Wang, Peng and Lin, Junyang and Zhou, Chang and Zhou, Jingren},
    journal={arXiv:2308.12966},
    year={2023}
}

@article{qwen2,
    title={Qwen2 Technical Report}, 
    author={An Yang and Baosong Yang and Binyuan Hui and Bo Zheng and Bowen Yu and Chang Zhou and Chengpeng Li and Chengyuan Li and Dayiheng Liu and Fei Huang and Guanting Dong and Haoran Wei and Huan Lin and Jialong Tang and Jialin Wang and Jian Yang and Jianhong Tu and Jianwei Zhang and Jianxin Ma and Jin Xu and Jingren Zhou and Jinze Bai and Jinzheng He and Junyang Lin and Kai Dang and Keming Lu and Keqin Chen and Kexin Yang and Mei Li and Mingfeng Xue and Na Ni and Pei Zhang and Peng Wang and Ru Peng and Rui Men and Ruize Gao and Runji Lin and Shijie Wang and Shuai Bai and Sinan Tan and Tianhang Zhu and Tianhao Li and Tianyu Liu and Wenbin Ge and Xiaodong Deng and Xiaohuan Zhou and Xingzhang Ren and Xinyu Zhang and Xipin Wei and Xuancheng Ren and Yang Fan and Yang Yao and Yichang Zhang and Yu Wan and Yunfei Chu and Yuqiong Liu and Zeyu Cui and Zhenru Zhang and Zhihao Fan},
    journal={arXiv:2407.10671},
    year={2024}
}

@ARTICLE{liu2024change,
    author={Liu, Chenyang and Chen, Keyan and Zhang, Haotian and Qi, Zipeng and Zou, Zhengxia and Shi, Zhenwei},
    journal={IEEE Transactions on Geoscience and Remote Sensing}, 
    title={Change-{A}gent: Toward Interactive Comprehensive Remote Sensing Change Interpretation and Analysis}, 
    year={2024},
    volume={62},
    pages={1-16}
}

@article{dou2026adaptovcd,
    title={Adapt{OVCD}: Training-Free Open-Vocabulary Remote Sensing Change Detection via Adaptive Information Fusion},
    author={Dou, Mingyu and Qiu, Shi and Hu, Ming and Chen, Yifan and Ye, Huping and Liao, Xiaohan and Sun, Zhe},
    journal={arXiv:2602.06529},
    year={2026}
}

@inproceedings{guo2026opendpropenvocabularychangedetection,
    title={Open{DPR}: Open-Vocabulary Change Detection via Vision-Centric Diffusion-Guided Prototype Retrieval for Remote Sensing Imagery}, 
    author={Qi Guo and Jue Wang and Yinhe Liu and Yanfei Zhong},
    booktitle={CVPR},
    year={2026}
}

@article{chen2021bit,
    title={Efficient transformer for remote sensing image change detection},
    author={Chen, Hao and Qi, Zipeng and Shi, Zhenwei},
    journal={IEEE Transactions on Geoscience and Remote Sensing},
    volume={60},
    pages={1--14},
    year={2021}
}

@inproceedings{zheng2021change,
    title={Change is {E}verywhere: Single-Temporal Supervised Object Change Detection in Remote Sensing Imagery},
    author={Zheng, Zhuo and Ma, Ailong and Zhang, Liangpei and Zhong, Yanfei},
    booktitle={ICCV},
    year={2021}
}

@inproceedings{bandara2022changeformer,
    title     = {A Transformer-Based Siamese Network for Change Detection},
    author    = {Bandara, Wele Gedara Chaminda and Patel, Vishal M.},
    booktitle = {IGARSS},
    year      = {2022}
}

@ARTICLE{li2024changedquestionansweringgrounding,
    title={Show Me What and Where has Changed? {Q}uestion Answering and Grounding for Remote Sensing Change Detection}, 
    author={Ke Li and Fuyu Dong and Di Wang and Shaofeng Li and Quan Wang and Xinbo Gao and Tat-Seng Chua},
    year={2024},
    journal={arxiv:2410.23828} 
}

@ARTICLE{mmodalcc2025,
    author={Karaca, Ali Can and Ozelbas, Enes and Berber, Saadettin and Karimli, Orkhan and Yildirim, Turabi and Amasyali, Mehmet Fatih},
    journal={IEEE Journal of Selected Topics in Applied Earth Observations and Remote Sensing}, 
    title={{Robust Change Captioning in Remote Sensing: SECOND-CC Dataset and MModalCC Framework}}, 
    year={2025},
    volume={18},
    pages={21494-21513}
}

@INPROCEEDINGS{noman2025cdchat,
    author={Noman, Mubashir and Ahsan, Noor and Naseer, Muzammal and Cholakkal, Hisham and Anwer, Rao Muhammad and Khan, Salman and Khan, Fahad Shahbaz},
    booktitle={IGARSS}, 
    title={{CDCHAT}: A Large Multimodal Model for Remote Sensing Change Description}, 
    year={2025}
}

@article{zhou2024geoground,
    title={Geo{G}round: A Unified Large Vision-Language Model for Remote Sensing Visual Grounding}, 
    author={Yue Zhou and Mengcheng Lan and Xiang Li and Litong Feng and Yiping Ke and Xue Jiang and Qingyun Li and Xue Yang and Wayne Zhang},
    year={2024},
    journal={arXiv:2411.11904} 
}

@article{lobry2020rsvqa,
    title={{RSVQA}: Visual Question Answering for Remote Sensing Data},
    volume={58},
    journal={IEEE Transactions on Geoscience and Remote Sensing},
    author={Lobry, Sylvain and Marcos, Diego and Murray, Jesse and Tuia, Devis},
    year={2020},
    pages={8555–8566} 
}

@article{su2026seg2changeadaptingopenvocabularysemantic,
    title={Seg2Change: Adapting Open-Vocabulary Semantic Segmentation Model for Remote Sensing Change Detection}, 
    author={You Su and Yonghong Song and Jingqi Chen and Zehan Wen},
    year={2026},
    journal={arXiv:2604.11231} 
}

@article{ZAN2025275,
    title = {Open-vocabulary generative vision-language models for creating a large-scale remote sensing change detection dataset},
    journal = {ISPRS Journal of Photogrammetry and Remote Sensing},
    volume = {225},
    pages = {275-290},
    year = {2025},
    author = {Yujie Zan and Shunping Ji and Songtao Chao and Muying Luo}
}

@ARTICLE{11205282,
    author={Chen, Yongqi and Feng, Shou and Zhao, Chunhui and Tang, Yingjie and Tang, Junjie and Dong, Di and Su, Nan},
    journal={IEEE Journal of Selected Topics in Applied Earth Observations and Remote Sensing}, 
    title={Deep Learning for High-Resolution Remote Sensing Change Detection: Task Taxonomy, Datasets, and Perspectives}, 
    year={2025},
    volume={18},
    pages={27886-27904}
}

@InProceedings{free-cd_eccv,
    author={Zhu, Yongshuo and Li, Lu and Chen, Keyan and Shi, Zhenwei and Zhou, Fugen},
    title={{Free-CD: Probabilistically Decoupled Training-Free Open-Vocabulary Change Detection with Resolution-Invariant Feature Inversion}},
    booktitle="ECCV",
    year="2026"
}

@InProceedings{Urooj_2021_CVPR,
    author    = {Urooj, Aisha and Kuehne, Hilde and Duarte, Kevin and Gan, Chuang and Lobo, Niels and Shah, Mubarak},
    title     = {{Found a Reason for me? Weakly-supervised Grounded Visual Question Answering using Capsules}},
    booktitle = {CVPR},
    year      = {2021}
}

@InProceedings{tian2020hiucdlargescaledataseturban,
    title={Hi-{UCD}: A Large-scale Dataset for Urban Semantic Change Detection in Remote Sensing Imagery}, 
    author={Shiqi Tian and Ailong Ma and Zhuo Zheng and Yanfei Zhong},
    year={2020},
    booktitle={NeurIPS Workshop on Machine Learning for the Developing World}, 
}

@InProceedings{wang2026_eccv,
      title={{RSICCLLM: A Multimodal Large Language Model for Remote Sensing Image Change Captioning}}, 
      author={Yelin Wang and Zijia Song and Shuo Ye and Chuanguang Yang and Miaoyu Wang and Yong Xu and Zhulin An and Yongjun Xu and Zitong Yu},
      year={2026},
      booktitle={ECCV},
}

@Article{rs18040541,
    AUTHOR = {Deng, Pei and Zhou, Wenqian and Wu, Hanlin},
    TITLE = {{DeltaVLM}: Interactive Remote Sensing Image Change Analysis via Instruction-Guided Difference Perception},
    JOURNAL = {Remote Sensing},
    VOLUME = {18},
    YEAR = {2026},
    pages = {541}
}

@article{bazi2026revisitingchangevqaremote,
    title={Revisiting Change {VQA} in Remote Sensing with Structured and Native Multimodal Qwen Models}, 
    author={Yakoub Bazi and Mohamad M. Al Rahhal and Mansour Zuair and Faroun Mohamed},
    year={2026},
    journal={arXiv:2604.18429}
}

@article{zheng2021rsivqa,
    author = {Zheng, Xiangtao and Wang, Binqiang and Du, Xingqian and Lu, Xiaoqiang},
    journal = {IEEE Transactions on Geoscience and Remote Sensing},
    title = {{Mutual Attention Inception Network for Remote Sensing Visual Question Answering}},
    year = {2021},
    volume={60},
    pages={1-14}
}

@article{yuan2022cdvqa,
    author = {Yuan, Zhenghang and Mou, Lichao and Xiong, Zhitong and Zhu, Xiao Xiang},
    year = {2022},
    title = {Change Detection Meets Visual Question Answering},
    journal = {IEEE Transactions on Geoscience and Remote Sensing},
    volume={60},
    pages={1-13},
}

@article{zhu2024semantic,
    title={{Semantic-CC: Boosting remote sensing image change captioning via foundational knowledge and semantic guidance}},
    author={Zhu, Yongshuo and Li, Lu and Chen, Keyan and Liu, Chenyang and Zhou, Fugen and Shi, Zhenwei},
    journal={IEEE Transactions on Geoscience and Remote Sensing},
    volume={62},
    pages={1--16},
    year={2024}
}

@article{liu2026rsunivlm,
    title = {{RSUniVLM: A unified vision-language model for remote sensing via Granularity-oriented MoE}},
    journal = {Pattern Recognition},
    volume = {179},
    pages = {113717},
    year = {2026},
    author = {Xu Liu and Zhouhui Lian},
}

@article{long2025bgsnet,
    title={{BGSNet: A boundary-guided Siamese multitask network for semantic change detection from high-resolution remote sensing images}},
    author={Long, Jiang and Liu, Sicong and Li, Mengmeng and Zhao, Hang and Jin, Yanmin},
    journal={ISPRS Journal of Photogrammetry and Remote Sensing},
    volume={225},
    pages={221--237},
    year={2025},
}

@ARTICLE{10740028,
    author={Shi, Jingye and Zhang, Mengge and Hou, Yuewu and Zhi, Ruicong and Liu, Jiqiang},
    journal={IEEE Transactions on Geoscience and Remote Sensing}, 
    title={A Multitask Network and Two Large-Scale Datasets for Change Detection and Captioning in Remote Sensing Images}, 
    year={2024},
    volume={62},
    pages={1-17}
}

@article{chen2024changemamba,
    author={Hongruixuan Chen and Jian Song and Chengxi Han and Junshi Xia and Naoto Yokoya},
    journal={IEEE Transactions on Geoscience and Remote Sensing}, 
    title={Change{M}amba: Remote Sensing Change Detection with Spatiotemporal State Space Model}, 
    year={2024},
    volume={62},
    pages={1-20}
}

@article{ding2024joint,
    title={Joint Spatio-Temporal Modeling for Semantic Change Detection in Remote Sensing Images},
    author={Ding, Lei and Zhang, Jing and Guo, Haitao and Zhang, Kai and Liu, Bing and Bruzzone, Lorenzo},
    journal={IEEE Transactions on Geoscience and Remote Sensing}, 
    year={2024},
    volume={62},
    pages={1-14}
}

@ARTICLE{ChangeLISA-2026,
  author={Jia, Xiangyu and Chen, Zhibo and Zhang, Shengyi and Xue, Xiaojing},
  journal={IEEE Transactions on Geoscience and Remote Sensing}, 
  title={Change-LISA: Language-Guided Reasoning for Remote Sensing Change Detection}, 
  year={2026},
  volume={64},
  number={},
  pages={1-15},}

@article{guo2025benchmarkinglinguisticdiversitylarge,
      title={Benchmarking Linguistic Diversity of Large Language Models}, 
      author={Yanzhu Guo and Guokan Shang and Chloé Clavel},
      year={2025},
          journal = {arXiv:2412.10271}
}

@article{cai2026earthonevision,
    author = {Cai, Miaoxin and Wang, Guanqun and Zhang, Wei and Zhou, Guangyao and Zhuang, Yin and Zhang, Tong and Wang, Hao and Chen, He and Li, Jun},
    year = {2026},
    title = {{Earth-OneVision: Extending Remote Sensing Multimodal Large Language Models to More Sensor Modalities and Tasks}},
    journal = {arXiv:2606.10819}
}

@article{li2026decodingdeltaunifyingremote,
    author={Xiaohe Li and Jiahao Li and Kaixin Zhang and Yuqiang Fang and Leilei Lin and Hong Wang and Haohua Wu and Zide Fan},
    title={{Decoding the Delta: Unifying Remote Sensing Change Detection and Understanding with Multimodal Large Language Models}},
    year={2026},
    journal={arXiv:2604.14044}
}

@ARTICLE{yang2021second,
    author={Yang, Kunping and Xia, Gui-Song and Liu, Zicheng and Du, Bo and Yang, Wen and Pelillo, Marcello and Zhang, Liangpei},
    journal={IEEE Transactions on Geoscience and Remote Sensing}, 
    title={Asymmetric Siamese Networks for Semantic Change Detection in Aerial Images}, 
    year={2022},
    volume={60},
    pages={1-18}
}

@inproceedings{varghese2025viewdelta,
    title={ViewDelta: Scaling Scene Change Detection through Text-Conditioning},
    author={Varghese, Subin and Gao, Joshua and Hoskere, Vedhus},
    booktitle={ICCV},
    year={2025}
}

@misc{openai2024gpt4o,
  title        = {GPT-4o System Card},
  author       = {{OpenAI}},
  year         = {2024},
  howpublished = {\url{https://openai.com/index/gpt-4o-system-card/}},
}

@misc{google2025gemini25flash,
  title        = {Start Building with Gemini 2.5 Flash},
  author       = {{Google DeepMind}},
  year         = {2025},
  howpublished = {\url{https://developers.googleblog.com/en/start-building-with-gemini-25-flash/}},
}

@misc{openai2025gpt41mini,
  title        = {GPT-4.1 Mini},
  author       = {{OpenAI}},
  year         = {2025},
  howpublished = {\url{https://platform.openai.com/docs/models/gpt-4.1-mini}},
}

@article{quenum2026lisat,
  title={Lisat: Language-instructed segmentation assistant for satellite imagery},
  author={Quenum, Jerome and Hsieh, Wen-Han and Wu, Tsung-Han Patrick and Gupta, Ritwik and Darrell, Trevor and Chan, David},
  journal={Advances in Neural Information Processing Systems},
  volume={38},
  year={2026}
}
\bibliographystyle{iclr2027_conference}

\newpage

\appendix

\section{Architecture and Implementation Details}
\subsection{Image Decoder Architecture}
\label{sec:supmat_image_decoder}
\begin{figure*}[htbp]
    \centering
    \resizebox{0.95\textwidth}{!}{%
    \begin{tikzpicture}[
        >=stealth, thick,
        font=\sffamily\scriptsize,
        tensor1d/.style={draw=black!70, fill=blue!5, rectangle, minimum width=2.2cm, minimum height=0.6cm, align=center, drop shadow={opacity=0.1}},
        llmtensor/.style={draw=black!70, fill=green!10, rectangle, minimum width=2.2cm, minimum height=0.6cm, align=center, drop shadow={opacity=0.1}},
        proj/.style={draw=purple!70, fill=purple!5, rounded corners=2pt, minimum width=1.8cm, minimum height=0.6cm, align=center},
        attn/.style={draw=purple!80, fill=purple!15, rounded corners=3pt, minimum width=2.2cm, minimum height=0.8cm, align=center, drop shadow={opacity=0.15}},
        tensor2d/.style={draw=black!70, fill=gray!10, rectangle, minimum width=1.8cm, minimum height=1.5cm, align=center, drop shadow={opacity=0.1}},
        unet/.style={draw=orange!80, fill=orange!15, rounded corners=4pt, minimum width=2.2cm, minimum height=1.4cm, align=center, drop shadow={opacity=0.15}},
        operator/.style={circle, draw=black!70, fill=white, inner sep=1pt, minimum size=0.5cm, align=center, font=\large},
        output/.style={draw=black!80, fill=yellow!10, thick, rectangle, minimum width=3cm, minimum height=1.4cm, align=center, drop shadow={opacity=0.2}}
    ]

    \node[tensor1d] (vpre) {Vis Tokens $V_{pre}$\\ \scriptsize $N \times 3584$};
    \node[tensor1d, below=1.0cm of vpre] (vpost) {Vis Tokens $V_{post}$\\\scriptsize $N \times 3584$};
    \node[llmtensor, below=1.2cm of vpost] (hidden) {LLM Hidden States\\\scriptsize $L \times 3584$};

    \node[proj, right=0.6cm of vpre] (proj_vpre) {Linear\\ \scriptsize $\to 256$};
    \node[proj, right=0.6cm of vpost] (proj_vpost) {Linear\\ \scriptsize $\to 256$};
    \node[proj, right=0.6cm of hidden] (proj_h) {Linear\\ \scriptsize $\to 256$};

    \draw[->] (vpre) -- (proj_vpre);
    \draw[->] (vpost) -- (proj_vpost);
    \draw[->] (hidden) -- (proj_h);

    \node[attn, right=1.0cm of proj_vpre] (attn_pre) {Cross-Attention};
    \node[attn, right=1.0cm of proj_vpost] (attn_post) {Cross-Attention};

    \draw[->] (proj_vpre) -- node[above, font=\scriptsize] {Q} (attn_pre);
    \draw[->] (proj_vpost) -- node[above, font=\scriptsize] {Q} (attn_post);

    \draw[->, green!50!black] (proj_h.east) -- ++(0.3,0) |- node[near end, below, font=\scriptsize] {K, V} (attn_pre.195);
    \draw[->, green!50!black] (proj_h.east) -- ++(0.3,0) |- node[near end, below, font=\scriptsize] {K, V} (attn_post.195);

    \node[tensor2d, right=0.8cm of attn_pre] (map_pre) {$F_{pre}$\\\scriptsize $37 \times 37 \times 256$};
    \node[tensor2d, right=0.8cm of attn_post] (map_post) {$F_{post}$\\\scriptsize $37 \times 37 \times 256$};

    \draw[->] (attn_pre) -- node[above, font=\scriptsize] {Reshape} (map_pre);
    \draw[->] (attn_post) -- node[above, font=\scriptsize] {Reshape} (map_post);

    \node[operator, right=0.6cm of map_pre, yshift=-0.8cm] (diff) {$-$};
    
    \draw[->] (map_pre.east) -| (diff.north);
    \draw[->] (map_post.east) -| (diff.south);

    \node[unet, right=0.6cm of diff, yshift=0.8cm] (unet_rel) {\textbf{Relevance Decoder}\\(U-Net style)\\\,\\\scriptsize Bilinear $\to$ ConvTranspose};
    \node[unet, right=0.6cm of diff, yshift=-0.8cm] (unet_change) {\textbf{Change Decoder}\\(U-Net style)\\\,\\\scriptsize Bilinear $\to$ ConvTranspose};
    \node[unet, right=1.8cm of map_post, yshift=-1.5cm] (unet_sem) {\textbf{Embedding Decoder}\\(U-Net style)\\\,\\\scriptsize Bilinear $\to$ ConvTranspose};

    \draw[->] (diff.east) |- (unet_rel.west);
    \draw[->] (diff.east) |- (unet_change.west);
    \draw[->, dashed] (map_pre.south) |- (unet_sem.165); 
    \draw[->, dashed] (map_post.south) |- (unet_sem.190);

    \node[output, right=0.8cm of unet_rel] (out_rel) {\textbf{Relevance Map}\\(Relevant / Not Relevant)\\\vspace{0.1cm}\scriptsize $2 \times 512 \times 512$};
    \node[output, right=0.8cm of unet_change] (out_change) {\textbf{Binary Map}\\(Change / No-Change)\\\vspace{0.1cm}\scriptsize $2 \times 512 \times 512$};
    \node[output, right=0.8cm of unet_sem] (out_sem) {\textbf{Semantic Embeddings}\\(Open-Vocabulary)\\\vspace{0.1cm}\scriptsize $2 \times 64 \times 512 \times 512$};

    \draw[->, very thick] (unet_rel) -- (out_rel);
    \draw[->, very thick] (unet_change) -- (out_change);
    \draw[->, very thick] (unet_sem) -- (out_sem);

    \begin{scope}[on background layer]
        \node[fill=blue!3, rounded corners, draw=blue!20, dashed, fit=(proj_vpre) (attn_post) (map_post), inner sep=8pt] (fusion_bg) {};
        \node[above=0.1cm of fusion_bg.north, font=\sffamily\bfseries\scriptsize, text=blue!80!black] {Multimodal Spatial Grounding};
    \end{scope}

    \end{tikzpicture}
    }
    \vspace{0.2cm}
    \caption{\textbf{Detailed Architecture of the Spatial Decoders.} Visual tokens from the \textit{pre-} and \textit{post-} images and textual tokens ($d_{llm}=3584$) are projected and fused via Cross-Attention, then reshaped into 2D latent maps. The difference map feeds both the \textit{Relevance Decoder} (query-targeted) and the \textit{Change Decoder} (global change). Concurrently, the \textit{Embedding Decoder} processes individual temporal states to produce high-resolution open-vocabulary embeddings.}
    \label{fig:decoder_arch}
\end{figure*}
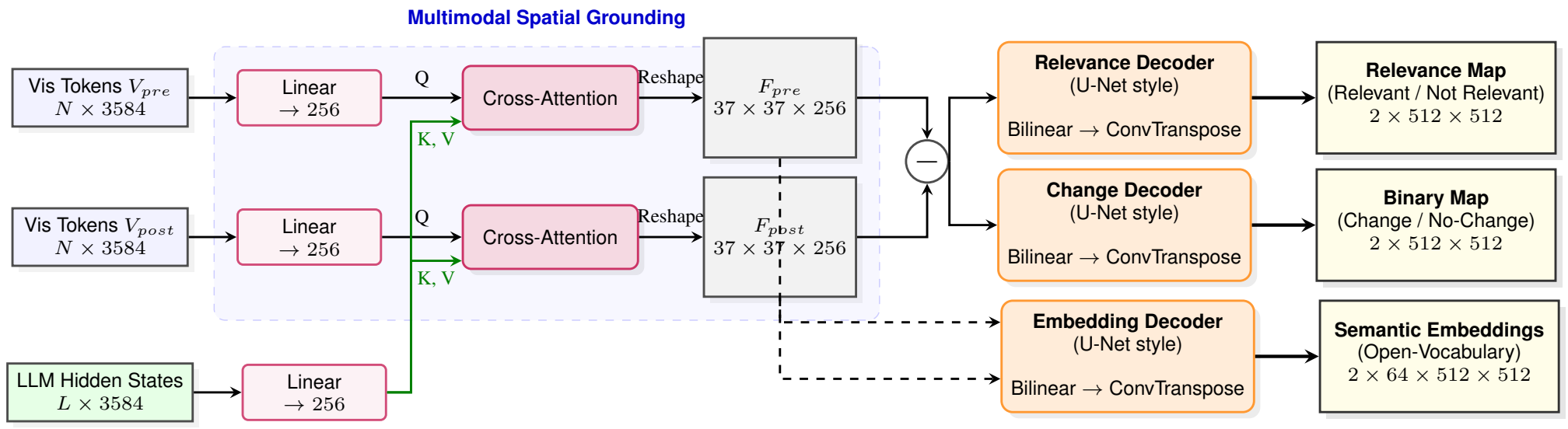

As mentioned in Section~\ref{sec:spat_grounding}, our framework introduces a dedicated spatial Image Decoder to transform the LLM's token-level representations into dense 2D pixel-wise predictions.
Figure~\ref{fig:decoder_arch} provides an overview of this module. 

The figure illustrates the complete forward pass, starting with the linear projection of the visual and textual tokens, followed by their multimodal fusion via cross-attention and their subsequent reshaping into 2D latent feature maps.
We further detail the parallel multi-branch U-Net topology. It highlights how the \textit{Relevance} and \textit{Change} decoders operate on the temporal difference between  the latent maps to produce binary masks. In parallel, the \textit{Embedding} decoder independently processes the pre- and post-event states to generate the 64-dimensional open-vocabulary semantic embeddings. The selection of a 64-dimensional latent space rather than a more compact 32-dimensional latent space was selected based on the results of an empirical ablation study.. As detailed in Tab.~\ref{tab:embedding_dim_ablation}, projecting the features into a 64D latent space retains more of the variance present in the original representations and exhibits better alignment with the embeddings produced by the CLIP text encoder, resulting in improved semantic prediction performance.

\begin{table}[htbp]
\centering
\scalebox{\tablescale}{
\begin{tabular}{l ccc}
\toprule
\textbf{Latent Dimension ($D$)} & \textbf{mIoU (FSC)} & \textbf{Cosine Similarity ($\rho$)} & \textbf{Explained Variance (PCA)} \\
\midrule
$32$ & 0.79 & 0.23 & 56\% \\
$\mathbf{64}$ & \textbf{0.83} & \textbf{0.26} & \textbf{70\%} \\
\bottomrule
\end{tabular}
}
\vspace{-.5em}
\caption{\textbf{Embedding space dimensionality ablation.} Comparison of spatial semantic grounding (mIoU) and embedding alignment quality (Cosine Similarity) when projecting visual features to a 32-dimensional versus a 64-dimensional latent space. The 64D space captures significantly more variance and aligns better with the fixed CLIP text embeddings.}
\label{tab:embedding_dim_ablation}
\end{table}

\subsection{Spatial Loss Functions Formulation}
\label{sec:app_loss_functions}

Training our spatial decoders requires handling severe class imbalance. This issue is particularly pronounced  for the \textit{Relevance} Decoder, where the queried target object often occupies only a small fraction of the overall image. To prevent the network from collapsing into trivial background predictions, we employ a combination of Dice Loss and Focal Binary Cross-Entropy (BCE).

Let $y \in \{0,1\}$ denote the ground-truth binary mask and $p \in [0,1]$ the predicted probability for a given pixel. 

\paragraph{Dice Loss.} 
The Dice Loss is applied to both the global Change Decoder ($\mathcal{L}_{\text{chg}}$) and the Relevance Decoder ($\mathcal{L}_{\text{rel}}$) to measure the spatial overlap between the prediction and the ground truth, which helps mitigate spatial class imbalance. It is defined as:
\begin{equation}
    \mathcal{L}_{\text{Dice}} = 1 - \frac{2 \sum y p}{\sum y + \sum p + \epsilon},
\end{equation}
where the sum is over the pixels and $\epsilon$ is a small smoothing constant to prevent division by zero.

\paragraph{Focal Loss for Relevance Prediction.} 
To strictly supervise the Relevance Decoder ($\mathcal{L}_{\text{rel}}$) against query-specific instance masks, the standard BCE loss is insufficient due to the overwhelming number of negative (background) pixels. We therefore replace it with a class-weighted  Focal BCE Loss:
\begin{equation}
    \mathcal{L}_{\text{Focal}} = - \alpha y (1-p)^\gamma \log(p) - (1-\alpha)(1-y) p^\gamma \log(1-p).
\end{equation}
We set the focusing parameter to $\gamma = 2.0$ to down-weight the contribution of easy-to-classify background pixels. Crucially, we assign a high weight to the positive class by setting $\alpha = 0.9$. This configuration heavily penalizes any missed targeted pixels (false negatives), helping the model ground the user's specific request in the 2D space despite the highly skewed spatial distribution.

\paragraph{Combined Objectives.}
The final spatial loss components are defined as follows (see Equation~\ref{eq:loss} for the full loss formulation).
\begin{align}
    \mathcal{L}_{\text{chg}} &= \mathcal{L}_{\text{BCE}} + \mathcal{L}_{\text{Dice}}, \\
    \mathcal{L}_{\text{rel}} &= \mathcal{L}_{\text{Focal}} + \mathcal{L}_{\text{Dice}}.
\end{align}

\subsection{Implementation Details and Computational Costs}
\label{sec:supmat_impl_details}

\paragraph{Training Setup.} 
Our unified architecture is trained end-to-end. The Large Language Model, the Vision Encoder, and the multimodal projector (MLP2x\_GELU) are initialized from the official VideoLLaMA3-7B checkpoint\footnote{VideoLLaMA3-7B: \url{https://huggingface.co/DAMO-NLP-SG/VideoLLaMA3-7B}}. To ensure stable convergence, we apply differential learning rates: a base learning rate of $1 \times 10^{-5}$ is used to fine-tune the pretrained modules, while a higher learning rate of $1 \times 10^{-4}$ is applied to the newly initialized spatial Image Decoder. The full model is trained on a single computing node equipped with 4~NVIDIA H100 GPUs for approximately 40~hours, using a global batch size of 40 without gradient accumulation.

\paragraph{Computational Costs.} 
We benchmark the inference efficiency of \PIPELINE~on a single NVIDIA H100 GPU. Operating with a batch size of 1, the model requires approximately 40~TFLOPs per image pair for a complete spatial and textual forward pass, executing in 247.1~ms. When accounting for the autoregressive generation loop, a full text sequence generation combined with spatial decoding takes an average of 875.7~ms per image pair.

\section{Open-Vocabulary Dataset Construction and Mask Generation}
\label{sec:OVgeneration_suppmat}

To bridge the gap between traditional closed-set remote sensing nomenclature (\textit{e.g.}, generic labels such as ``\textit{building}'' or ``\textit{vegetation}'') and the rich, descriptive capabilities required for open-ended Visual Question Answering, we redesign our dataset construction pipeline using a Large Multimodal Model (LMM). Specifically, we design a highly scalable, automated pipeline leveraging the Gemini API to extract, curate, and spatially ground an open vocabulary of highly descriptive concepts.

\subsection{LMM-Driven Concept Extraction via Gemini API}
\label{sec:OVgeneration_suppmat_gemini}
Unlike previous approaches that rely on unconstrained image captioning, we formulate the concept extraction as a constrained JSON generation task. For each mono-temporal image in our training corpus, we use the Gemini API, with images processed asynchronously via the Batch API to efficiently scale to hundreds of thousands of images.
To ensure that the newly discovered open-vocabulary terms remain spatially grounded, the prompt provided to Gemini includes the list of the generic classes known to be present in the image (derived from the three original datasets). The model is instructed to analyze the visual content and to output a structured JSON file, mapping each of these generic classes to a list of highly specific, context-aware descriptive terms. 
For example, for the generic class  \textit{building}, the API is prompted to return specific descriptors observed in the image, yielding outputs such as \texttt{\{"building": ["residential house with red roof", "industrial warehouse"]\}}. A 3x3 image grid is used to spatially anchor each descriptor (see top left of Fig.~\ref{fig:qa_templates} for a visualization of the grid). For each date, Gemini extracts fine-grained concepts, identifies the specific grid zones in which they occur, and maps them to their original coarse classes. This explicit mapping allows each generated open-vocabulary term to be associated with a corresponding generic class and its spatial footprint. This 3$\times$3 grid identification over the 100,000 images of our dataset has a much lower computational cost than other possible segmentation strategies (\textit{e.g.}, SAM-based instance extraction). However, this design choice does not allow methods trained on this dataset to reliably separate different subtypes of the same class if they fall within the same grid zone. However, this case doees not occur frequently, since each cell only covers one ninth of the image (\textit{e.g.}, 34$\times$34$\,$m on VHR datasets such as FSC-180k).

Implementing this large-scale constrained extraction required careful logistical planning to remain cost-free and respect API rate limits. Specifically, we relied on the free tier of the \texttt{gemini-3.5-flash-lite} model. To process more than 100,000 mono-temporal images within the free tier's strict requests-per-minute constraints, the extraction script was executed continuously in the background over several days. We optimized our asynchronous calls by grouping 30 images per request, prompting the model to generate the structured JSON outputs for the entire image grid simultaneously. 

While one might question why such a capable commercial Vision-Language Model (VLM) was not employed directly for the change detection task, several practical limitations make their use as the primary predictive model less suitable for our setting. Fundamentally, closed-source APIs lack the architectural flexibility required for our pipeline and rely on black-box mechanics that hinder scientific reproducibility and may limit reproducibility and access to domain-specific fine-tuning. Furthermore, these large commercial models would introduce substantial computational and financial costs for our use case.

Therefore, the Gemini API was strictly leveraged as an offline ``data engine`` to overcome the limitations of generic class names and enrich our training set. To support open science and foster further research, the resulting LLM-enriched open-vocabulary masks and the generated Q/A datasets will be made publicly available alongside our code.

\subsection{Vocabulary Refinement and Semantic Clustering}
\label{sec:OVgeneration_suppmat_clustering}
The raw outputs from the Gemini API form a large corpus of diverse linguistic expressions. We apply a strict curation process to transform them into a robust training target. First, we apply Natural Language Processing (NLP) normalization techniques (lowercasing, punctuation removal, and lemmatization) to eliminate syntactic noise and deduplicate identical concepts. 
Next, we embed all unique expressions using a pretrained CLIP text encoder. We perform semantic clustering based on cosine similarity to group synonymous or overly granular descriptions (\textit{e.g.}, merging ``small dirt path'' and ``unpaved dirt trail''). This refinement process successfully reduces the initial large pool of raw extractions down to a highly curated, semantically coherent  vocabulary of approximately 4,000~distinct open-vocabulary concepts, while preserving their hierarchical link to the original coarse classes.

\subsection{CLIP Embedding Alignment and Open-Vocabulary Mask Generation}
The final step consists of converting the traditional semantic supervision into an open-vocabulary format compatible with our embedding-based loss ($\mathcal{L}_{\text{emb}}$, see Equation~\ref{eq:loss}). 
First, the vocabulary of $\sim$4,000 concepts is processed through the CLIP text encoder and stored as a static dictionary of high-dimensional text embeddings. 
Then, for each image in the dataset, we dynamically construct \textit{open-vocabulary semantic masks}. Rather than assigning a standard integer class ID (\textit{e.g.}, 0 to 30) for each pixel, we replace the generic labels with the specific open-vocabulary concepts identified by Gemini for the corresponding image. More precisely, the OVCD mask is computed as the intersection of the selected coarse-class mask from the annotations of the dataset and the grid zone identified by Gemini.
Consequently, the ground-truth spatial masks are transformed into dense tensors referencing the CLIP embeddings of these specific terms. During training, the Image Decoder is supervised to project visual features into this shared text-vision latent space, optimizing the cosine similarity between the pixel-level visual embeddings and the CLIP embeddings of the target concepts. 
Simultaneously, these specific terms are injected into the automated question-answer templates (see Section~\ref{subsec:data_construction}), promoting alignment between the rich textual descriptions generated by the language model and the precise spatial targets predicted by the vision decoder.
To produce the OVCD mask, we compute the intersection of the selected coarse-class mask and the identified zone. Residential buildings and warehouses in different zones can therefore receive different labels despite sharing the original building class.

\subsection{Question-Answering generation pipeline}
\label{sec:qa_generation_suppmat}

\begin{figure}[htbp]
    \centering
    \resizebox{\linewidth}{!}{
        \begin{tikzpicture}[
    >=Stealth,
    font=\sffamily\scriptsize,
    gridline/.style={black!15, thin},
    mapborder/.style={black, thick},
    proc/.style={draw=purple!80, fill=purple!5, text width=6.2cm, align=center, rounded corners, inner sep=1.5mm, font=\scriptsize\bfseries},
    attrbox/.style={draw=#1!70, fill=#1!2, text width=3.8cm, align=left, inner sep=1.5mm, rounded corners},
    qabox/.style={draw=green!60!black, fill=green!2, rounded corners, text width=7.2cm, align=left, inner sep=2mm},
    templatebank/.style={draw=black!40, fill=gray!5, dashed, text width=7.5cm, align=left, inner sep=2.5mm, font=\tiny},
    grass/.style={fill=green!40},
    urban/.style={fill=gray!40},
    water/.style={fill=blue!30}
]

\newcommand{\drawsmallmap}[4]{
    \begin{scope}[shift={#1}]
        \fill[white] (0,0) rectangle (2,2);
        #3 
        \draw[gridline] (0,0) grid[step=0.666] (2,2);
        \draw[mapborder] (0,0) rectangle (2,2);
        \node[above=1mm, font=\scriptsize\bfseries] at (1,2) {#2};
        \coordinate (#4_bottom) at (1,0);
    \end{scope}
}

\drawsmallmap{(0.0, 8.5)}{Pre-change}{
    \draw[grass] (0.2,1.4) -- (0.8,1.3) -- (0.6,1.8) -- (0.1,1.8) -- cycle;
    \draw[water] (1.3,0.3) -- (1.8,0.4) -- (1.6,0.9) -- (1.2,0.8) -- cycle;
}{mapA}

\drawsmallmap{(3.0, 8.5)}{Post-change}{
    \draw[urban] (0.15,1.35) -- (0.85,1.45) -- (0.75,1.9) -- (0.2,1.85) -- cycle;
    \draw[water] (1.3,0.3) -- (1.8,0.4) -- (1.6,0.9) -- (1.2,0.8) -- cycle; 
}{mapB}

\node[templatebank] (bank) at (10.0, 7.5) {
    \textbf{\normalsize Template Bank}\\[2mm]
    
    \textbf{1. Standard Change}\\
    \textcolor{black!60}{Q:} "What type of land cover change is visible?"\\
    \textcolor{black!60}{A:} "The area changed from \{pre\} to \{post\} \{zone\}."\\[1.5mm]
    
    \textbf{2. Area / Extent}\\
    \textcolor{black!60}{Q:} "How large is the change \{zone\}?"\\
    \textcolor{black!60}{A:} "The change from \{pre\} to \{post\} covers \{area\} \{zone\}."\\[1.5mm]
    
    \textbf{3. Replacement}\\
    \textcolor{black!60}{Q:} "What replaced \{pre\} \{zone\}?"\\
    \textcolor{black!60}{A:} "\{post\} replaced it \{zone\}."\\[1.5mm]
    
    \textbf{4. Localization}\\
    \textcolor{black!60}{Q:} "Where did a change from \{pre\} to \{post\} occur?"\\
    \textcolor{black!60}{A:} "It occurred \{zone\}."\\[1.5mm]

    \textbf{5. Hard Negative}\\
    \textcolor{black!60}{Q:} "What did the \{pre\} area change into \{zone\}?"\\
    \textcolor{black!60}{A:} "It did not change, it is still \{pre\} \{zone\}."\\[1.5mm]

    \textbf{6. Contrast}\\
    \textcolor{black!60}{Q:} "Is the land cover the same before and after \{zone\}?"\\
    \textcolor{black!60}{A:} "No, it changed from \{pre\} to \{post\} \{zone\}."
};

\node[proc] (inter) at (2.5, 7.3) {Spatial Intersection \& Spatial Attribute Extraction};

\draw[->] (mapA_bottom) -- ++(0,-0.3) -| (inter.160);
\draw[->] (mapB_bottom) -- ++(0,-0.3) -| (inter.20);

\begin{scope}[shift={(1.5, 4.5)}]
    \draw[black!10, fill=gray!2] (0,0) rectangle (2,2);
    \node[above, font=\tiny\bfseries] at (1,2) {Change Trajectory Overlay};
    
    \draw[grass, opacity=0.4] (0.2,1.4) -- (0.8,1.3) -- (0.6,1.8) -- (0.1,1.8) -- cycle;
    \draw[urban, opacity=0.6] (0.15,1.35) -- (0.85,1.45) -- (0.75,1.9) -- (0.2,1.85) -- cycle;
    
    \node[font=\tiny, orange] at (1.5, 1.6) {$\cap \neq \emptyset$};
    \draw[->, orange, ultra thin] (1.2, 1.6) -- (0.8, 1.6);
    
    \draw[mapborder, thin] (0,0) rectangle (2,2);
    \coordinate (overlap_top) at (1, 2);
    \coordinate (overlap_bottom) at (1, 0);
\end{scope}

\draw[->] (inter.south) -- (overlap_top);

\node[attrbox=orange] (attr_c) at (0.5, 3.0) {
    \textbf{Extracted Trajectory}\\
    \textit{Pre:} Grass $\rightarrow$ \textit{Post:} Warehouse\\
    \textit{Zone:} NW (ID: 0)\\
    \textit{Area:} 1250 $m^2$
};

\node[attrbox=cyan] (attr_s) at (4.5, 3.0) {
    \textbf{Extracted Stable Area}\\
    \textit{Label:} Pond (Pre=Post)\\
    \textit{Zone:} SE (ID: 8)\\
    \textit{Area:} 840 $m^2$
};

\draw[->] (overlap_bottom) ++ (-0.2,0) -- ++(0,-0.6) -| (attr_c.north);
\draw[->] (overlap_bottom) ++ (0.2,0) -- ++(0,-0.6) -| (attr_s.north);

\node[qabox] (qa_c) at (2.5, 0) {
    \textbf{Final VQA Sample (Change)}\\[1mm]
    \textbf{Q:} How did the land cover change \textbf{in the northwestern section}?\\[1mm]
    \textbf{A:} The land cover shifted from \textbf{grass} to \textbf{warehouse} \textbf{in the northwestern section}.
};

\node[qabox] (qa_s) at (10.0, 0) {
    \textbf{Final VQA Sample (Hard Negative)}\\[1mm]
    \textbf{Q:} What did the \textbf{pond} area change into \textbf{in the southeastern section}?\\[1mm]
    \textbf{A:} It did not change, it is still \textbf{pond} \textbf{in the southeastern section}.
};

\draw[->, gray, thick] (attr_c.south) -- ++(0,-0.4) -| (qa_c.150);
\draw[->, gray, thick] (attr_s.south) -- ++(0,-0.6) -| (qa_s.150);

\draw[->, gray, thick, dashed] (bank.south) -- (qa_s.north);
\draw[->, gray, thick, dashed] (bank.235) -- ++(0,-3) -| (qa_c.30);

\end{tikzpicture}
    }
    \caption{Overview of our automated Question-Answering (QA) generation pipeline.}
    \label{fig:qa_templates}
\end{figure}
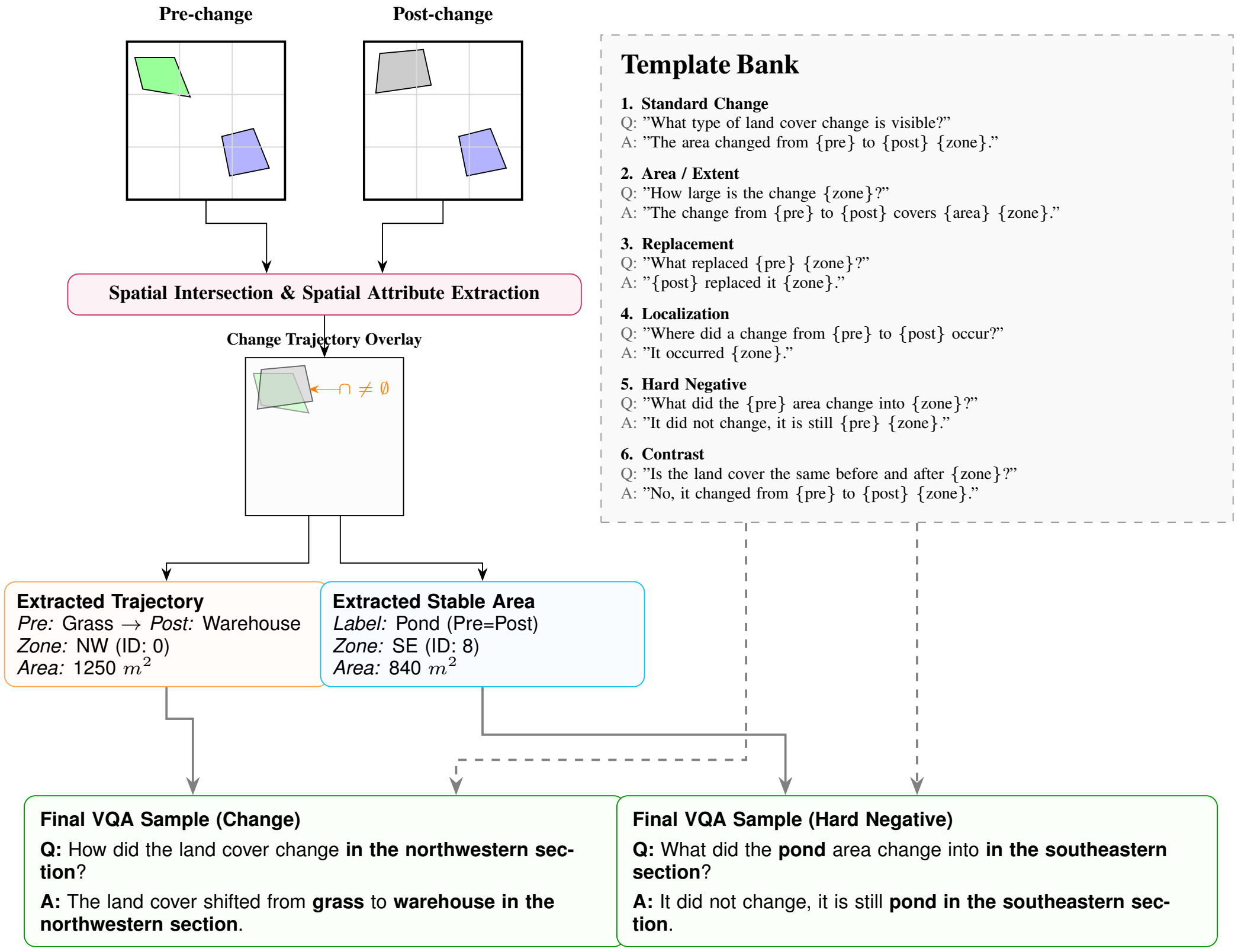

Training \PIPELINE~requires converting raw semantic maps into structured visual question-answering (VQA) pairs. As illustrated in Fig.~\ref{fig:qa_templates}, our automated QA generation pipeline systematically extracts spatial and semantic attributes from pre- and post-change labels provided by the dataset.
\begin{compactenum}
\item Intersecting the two maps allows us to retrieve both the spatial and semantic information of changed areas (\eg grass $\rightarrow$ warehouse) as well as stable areas (\eg unchanged ponds).
\item We decompose these areas into individual objects  (instances) using a SLIC-based segmentation \citep{SLIC}.
\item  The spatial and semantic information is then injected into a "Template Bank". This bank contains various query structures, including standard change descriptions, spatial extent inquiries, and hard negatives to mitigate model hallucinations. The six categories are detailed in Fig.~\ref{fig:qa_templates}.
\end{compactenum}

\begin{figure}[htbp]
\centering
\resizebox{\linewidth}{!}{
        \input{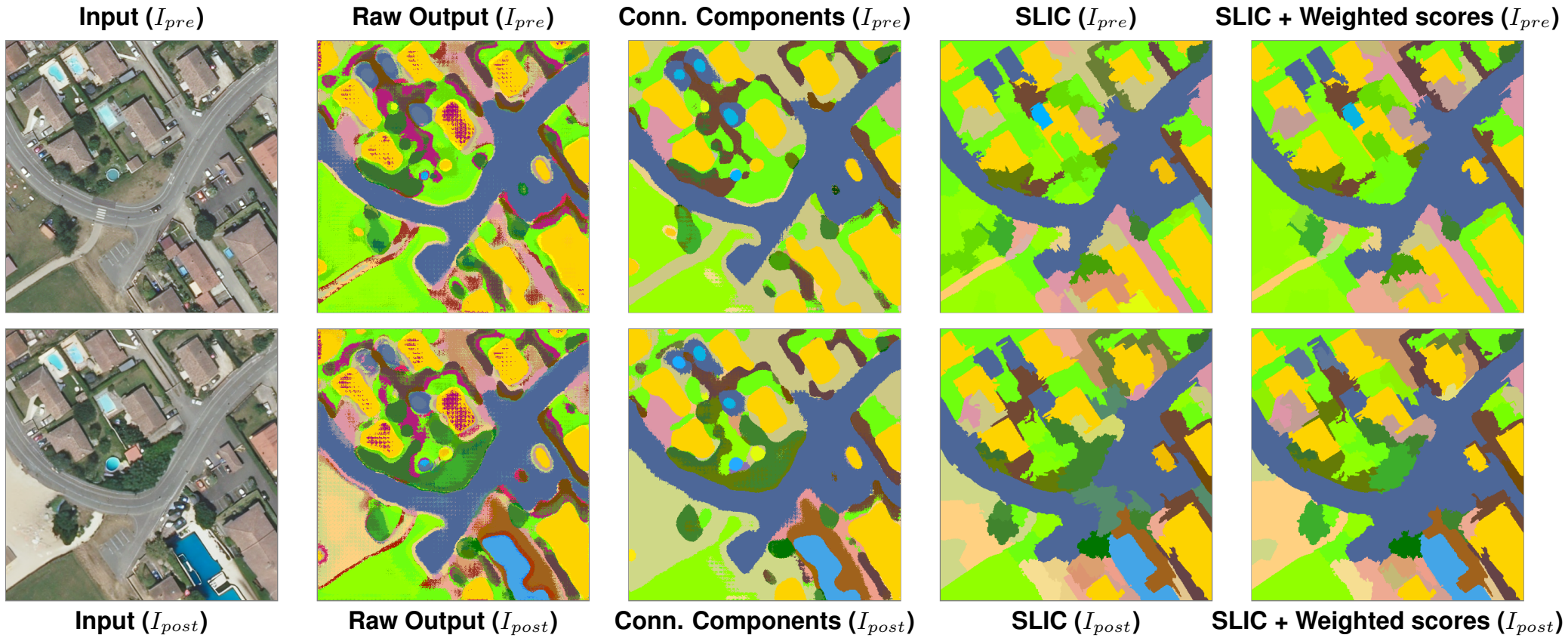}
    }
    \caption{Fine-grained semantic segmentation: we visually compare the raw output of our method with the outputs obtained with connected-component voting, SLIC voting, and frequency-weighted SLIC voting (color code in Fig.~\ref{fig:cdvqa}).}
    \label{fig:postproc}
\end{figure}

\section{Qualitative assessment}
\label{sec:qualitative_assessment}
Fig.~\ref{fig:cdvqa} illustrates the performance of \PIPELINE~on both dense semantic segmentation and localized CDVQA. The predicted semantic masks show detailed spatial delineation across a wide variety of classes and intra-class variations. Fine-grained segmentation is obtained by refining the raw dense predictions using SLIC superpixels, majority voting, and frequency-based weighting, which favors more frequent vocabulary terms. The model also grounds localized text prompts, enabling localized change captioning for specific areas. 

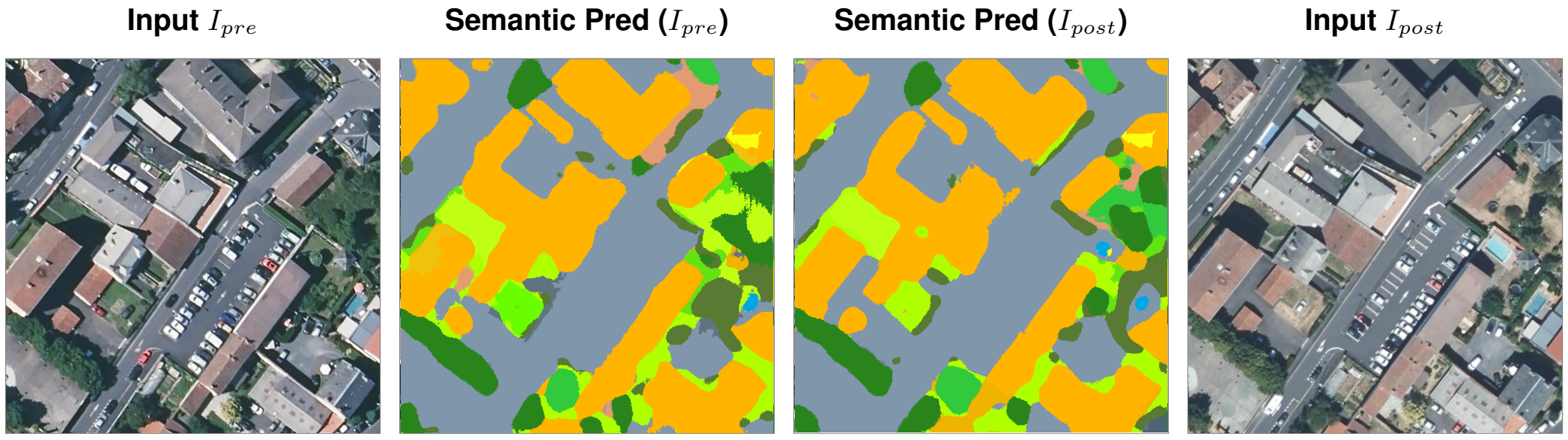
Fig.~\ref{fig:postproc} compares the raw output with connected-component voting, SLIC voting, and frequency-weighted SLIC voting. Each pixel is assigned the concept with the highest similarity score, yielding the raw prediction. In the weighted version, we add $\lambda \times w_c$ to each similarity score, where $w_c$ is the normalized log-frequency of the target concept, and $\lambda$ is a hyperparameter set to 0.04. Pixels are then grouped using SLIC or connected components, and each region receives its most frequently predicted concept. These operations reduce local fragmentation and produce more homogeneous semantic maps. Frequency-weighted scores counteract some labeling artifacts within SLIC superpixels. Connected-component post-processing can better preserve small objects, as it does not impose a predefined minimal region size.

\begin{figure}[htbp]
\centering
\resizebox{\linewidth}{!}{
        \input{figures/referring.tex}
    }
    \caption{Multimodal understanding and spatial reasoning in complex urban scenes. The model  performs standard VQA (counting) without collapsing into rigid change-captioning templates, while also accurately grounding and describing prior states in trajectory-based queries (color code in Fig.~\ref{fig:cdvqa}).}
    \label{fig:referring}
\end{figure}

Fig.~\ref{fig:referring} highlights our model's versatility and robustness in complex environments. Notably, the model accurately answers standard, non-change VQA queries, such as counting small objects. This qualitative example suggests that our anti-forgetting strategy successfully preserves general VQA capabilities, reducing the tendency to rely on rigid, formatted change-captioning templates. Simultaneously, the model demonstrates strong RCD capabilities by identifying the prior state of a specific transitioned area based on a trajectory query.

Beyond image-level CD, \PIPELINE~isolates specific transitions based on the user's query (Fig.~\ref{fig:relevance}). While the standard binary change mask captures all modified areas in the scene (\eg both new buildings and new parking lots), the predicted relevance mask aligns with the user's targeted query. By precisely masking only the requested transition and ignoring unrelated changes, the model is able to perform query-conditioned spatial grounding.

\begin{figure}[htbp]
\centering
\resizebox{\linewidth}{!}{
        \input{figures/relevance.tex}
    }
    \caption{Spatial visual grounding using the relevance mask. Unlike a global binary change mask that highlights all scene modifications, the predicted relevance mask isolates the specific transition (tree $\rightarrow$ building), targeted by the user's query.}
    \label{fig:relevance}
\end{figure}
\begin{figure}[htbp]
\centering
\resizebox{\linewidth}{!}{
        \input{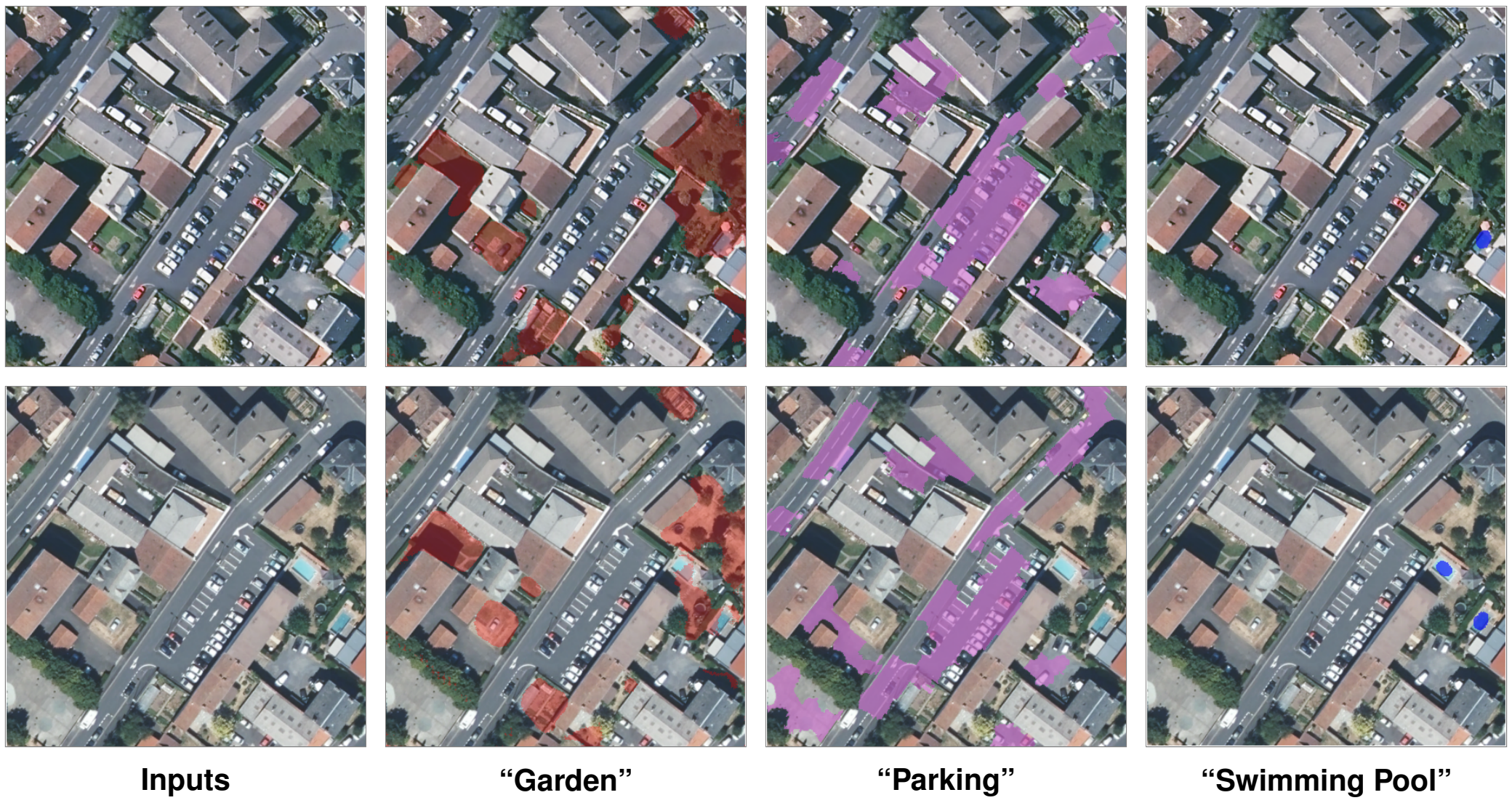}
    }
    
\caption{\textbf{Open-vocabulary change detection (OVCD) capabilities.} The model dynamically localizes open-vocabulary concepts across the input images by thresholding similarity scores between dense spatial embeddings and textual queries (Fig.~\ref{fig:decoder_arch}).}
\label{fig:ovcd}
\end{figure}

Finally, Fig.~\ref{fig:ovcd} illustrates the extension of RCD into an open-vocabulary setting. Moving beyond a predefined closed set of classes, the model successfully localizes open-vocabulary concepts by computing similarity scores between dense spatial embeddings and text queries, using  a proportional thresholding mechanism. The model successfully localizes small instances like swimming pools and performs well on gardens. While parking areas are generally well delineated, we observe occasional leakage into visually and texturally continuous roads, alongside minor boundary deviations  near building walls. These artifacts underscore the difficulty of localizing concepts on visually continuous man-made surfaces, while also illustrating the model's strong generalization capabilities.

To further characterize the behavior of \PIPELINE, Fig.~\ref{fig:supmat} and~\ref{fig:supmat2} present qualitative results across diverse conversational scenarios and image resolutions. Fig.~\ref{fig:supmat} highlights complex multimodal interactions, including temporal ordering, detailed  land-cover change descriptions, and localized stable-state identification (hard negatives). Moreover, Fig.~\ref{fig:supmat2} demonstrates the model's ability to summarize large-scale macroscopic transitions. These examples feature significantly different spatial resolutions, ranging from Very High Resolution imagery (Fig.~\ref{fig:supmat}) to the lower-resolution inputs typical from the SECOND-CC dataset (Fig.~\ref{fig:supmat2}). This contrast illustrates the ability of our multi-dataset training strategy, allowing the model to consistently consistent  semantics and reason effectively across varying scales.

\begin{figure}[htbp]
\centering
\resizebox{\linewidth}{!}{
        \input{figures/supmat_reasoning.tex}
    }
    
\caption{Complex multimodal tasks and localized question answering on VHR imagery (HiUCD dataset). The color code is provided in Fig.~\ref{fig:cdvqa}.}

\label{fig:supmat}
\end{figure}

\begin{figure}[htbp]
\centering
\resizebox{\linewidth}{!}{
        \input{figures/supmat_large_change.tex}
    }
    
\caption{Large-scale change summarization on lower-resolution imagery (SECOND-CC dataset). The color code is provided in Fig.~\ref{fig:cdvqa}.}
\label{fig:supmat2}
\end{figure}

\section{Open-Vocabulary quantitative Evaluation}
\label{sec:OVCD_quanti_supmat}

Traditional OVCD methods usually generate textures for some target classes (\textit{e.g.}, the 6 classes of the SECOND dataset) during training: the model learns to recognize them, and then infer that class on the test dataset. This means that this is the dataset that has not been seen, not the concept itself. The possible output classes are therefore limited to the \textit{a priori} generated textures. They do not provide any evaluation protocol for concepts absent from existing datasets.

With 4,000$\:$extracted concepts, expert-reviewed validation samples would be hard to retrieve: our approach to OVCD does not lend itself to traditional quantitative evaluation. We designed an alternative experiment based on a held-out strategy: we test the transfer capabilities of \PIPELINE~on concepts that were never seen during training.
\begin{itemize}
    \item We partitioned the entire vocabulary into $N$ clusters.
    \item We selected $k$ held-out clusters and isolated all image pairs containing at least one concept from these clusters to form the test set, while the remaining image pairs were used to create the training set.
    \item After training, we computed cluster-level mIoU on unseen concepts on the test set.
\end{itemize}
Experiments were performed for N=50 and N=100, with k=5. Grouping concepts provides more support than evaluating rare concepts individually. Results are presented in Table~\ref{tab:ovcd_heldout}, and the corresponding prediction distributions are shown in Fig.~\ref{fig:ovcd_50_confusions} and~\ref{fig:ovcd_100_confusions}.\\ 
The IoU remains zero (or near zero) for several concepts such as \textit{sports court} or \textit{green roof building}, which is not surprising since the model has never seen these concepts while learning other concepts that are visually close (\textit{grassy field} for \textit{sports court} or \textit{industrial building roof} for \textit{green roof building}, see Fig.~\ref{fig:ovcd_50_confusions} and~\ref{fig:ovcd_100_confusions}). 
As shown on these figures, \PIPELINE~shows strong results (prediction $>$ 60\%) for the 5 concepts, when considering semantic proximity with the predicted elements.
To be identified in this setting, concepts must be well-recognizable and sufficiently distinguishable from the concepts seen during training (which happens for instance for the \textit{vineyard} or \textit{turbid pond} concepts).

\begin{table}[htbp]
\centering
\scalebox{\tablescale}{
\begin{tabular}{lc}
\toprule
\multicolumn{2}{c}{\cellcolor{CDspat}\textbf{OVCD | 50 clusters}} \\
\midrule
\textbf{Held-out concept} & \textbf{IoU} \\
\midrule
Large pine tree & 25.4 \\
Large scale vineyard row & 65.5 \\
Sports court & 0.0 \\
Gravel ground & 0.1 \\
Hedge boundary & 0.0 \\
\midrule
\textbf{Mean IoU (unseen)} & \textbf{18.2} \\
\bottomrule
\end{tabular}
\hspace{0.4cm}
\begin{tabular}{lc}
\toprule
\multicolumn{2}{c}{\cellcolor{CDspat}\textbf{OVCD | 100 clusters}} \\
\midrule
\textbf{Held-out concept} & \textbf{IoU} \\
\midrule
Sparse scrub & 9.6 \\
Tree cluster & 14.1 \\
Vineyard row & 80.2 \\
Green roof building & 0.0 \\
Turbid pond & 28.8 \\
\midrule
\textbf{Mean IoU (unseen)} & \textbf{26.5} \\
\bottomrule
\end{tabular}
}
\caption{\textbf{OVCD performance on unseen concepts.}
IoU (\%) evaluated on 8,000 test image pairs across two independent vocabulary clusterings ($N=50$ and $N=100$ clusters). For each experiment, $k=5$ concept clusters are completely removed from the training set and hereby named after their representative label. Details are provided in Fig.~\ref{fig:ovcd_50_confusions} and~\ref{fig:ovcd_100_confusions}. }
\label{tab:ovcd_heldout}
\end{table}

\input{tables/ovcd50.tex}

\input{tables/ovcd100.tex}

\end{document}